\PassOptionsToPackage{table,dvipsnames}{xcolor}
\documentclass{article}
\usepackage{netspace_preprint,times}

\usepackage{amsmath,amssymb,amsthm,mathtools}
\usepackage{booktabs}
\usepackage{tabularx,array}
\usepackage{multirow}
\usepackage{graphicx}
\usepackage{caption}
\usepackage{xcolor}
\usepackage{enumitem}
\usepackage{microtype}
\usepackage{hyperref}
\hypersetup{
  hidelinks,
  pdftitle={Spatial Heterogeneity That Matters: An Application-Oriented Benchmark for Mobile Traffic Modeling},
  pdfauthor={Shiyuan Zhang, Can Rong, Hongyang Du}
}
\usepackage{url}
\usepackage[capitalise,noabbrev]{cleveref}
\usepackage{xspace}
\ifdefined\pdfminorversion\pdfminorversion=7\fi

\usepackage{etoolbox}
\makeatletter
\ifdefined\pdfximage
  \@ifundefined{Gread@transgrouptrue}{%
    \patchcmd{\Gread@@pdftex}{\pdfximage}{%
      \pdfximage\ifx\Gin@pagebox\@empty\else
        attr{/Group<</S/Transparency/K false/I false>>}%
      \fi}{}{}%
  }{}
\fi
\makeatother

\ifdefined\pdfglyphtounicode
  \IfFormatAtLeastTF{2026-06-01}{}{%
    \AddToHook{env/align/begin}{}%
    \pdfglyphtounicode{braceleftBigg}{007B FE04}
    \pdfglyphtounicode{braceleftbigg}{007B FE03}
    \pdfglyphtounicode{braceleftbt}{23A9}
    \pdfglyphtounicode{braceleftmid}{23A8}
    \pdfglyphtounicode{bracelefttp}{23A7}
    \pdfglyphtounicode{bracerightBigg}{007D FE04}
    \pdfglyphtounicode{bracketleftBig}{005B FE02}
    \pdfglyphtounicode{bracketleftbig}{005B FE01}
    \pdfglyphtounicode{bracketleftbigg}{005B FE03}
    \pdfglyphtounicode{bracketrightBig}{005D FE02}
    \pdfglyphtounicode{bracketrightbig}{005D FE01}
    \pdfglyphtounicode{bracketrightbigg}{005D FE03}
    \pdfglyphtounicode{hatwide}{02C6 FE01}
    \pdfglyphtounicode{hatwider}{02C6 FE02}
    \pdfglyphtounicode{integraldisplay}{222B FE02}
    \pdfglyphtounicode{mapsto}{21A6}
    \pdfglyphtounicode{parenleftBig}{0028 FE02}
    \pdfglyphtounicode{parenleftBigg}{0028 FE04}
    \pdfglyphtounicode{parenleftbig}{0028 FE01}
    \pdfglyphtounicode{parenleftbigg}{0028 FE03}
    \pdfglyphtounicode{parenleftbt}{239D}
    \pdfglyphtounicode{parenlefttp}{239B}
    \pdfglyphtounicode{parenrightBig}{0029 FE02}
    \pdfglyphtounicode{parenrightBigg}{0029 FE04}
    \pdfglyphtounicode{parenrightbig}{0029 FE01}
    \pdfglyphtounicode{parenrightbigg}{0029 FE03}
    \pdfglyphtounicode{parenrightbt}{23A0}
    \pdfglyphtounicode{parenrighttp}{239E}
    \pdfglyphtounicode{radicalBigg}{221A FE04}
    \pdfglyphtounicode{radicalbig}{221A FE01}
    \pdfglyphtounicode{summationdisplay}{2211 FE02}
    \pdfglyphtounicode{summationtext}{2211 FE01}
    \pdfglyphtounicode{tildewide}{02DC FE01}
    \pdfglyphtounicode{vextendsingle}{20D3}
  }
\fi

\definecolor{deepblue}{HTML}{2166AC}
\definecolor{markgray}{HTML}{6B7280}

\newcommand{\methodname}{\textsc{NetSpace-Bench}\xspace}
\newcommand{\sads}{\mathrm{SAD}^{\star}}
\newcommand{\regret}{\mathrm{regret}}
\newcommand{\cmark}{\textcolor{deepblue}{\checkmark}}
\newcommand{\pmark}{\textcolor{markgray}{\checkmark}}

\theoremstyle{definition}
\newtheorem{definition}{Definition}

\setlist[itemize]{leftmargin=1.35em,itemsep=1pt,topsep=2pt,parsep=0pt}
\setlist[enumerate]{leftmargin=1.6em,itemsep=1pt,topsep=2pt,parsep=0pt}

\title{Spatial Heterogeneity That Matters: \\ An Application-Oriented Benchmark for \\ Mobile Traffic Modeling}

\newcommand{\email}[1]{\href{mailto:#1}{\texttt{#1}}}
\author{%
  {\large\bfseries Shiyuan Zhang\textsuperscript{1,*}\qquad
   Can Rong\textsuperscript{2,*,\textdagger}\qquad
   Hongyang Du\textsuperscript{1,\textdaggerdbl}}\\[5pt]
  \small
  \textsuperscript{1}\,The University of Hong Kong, Hong Kong\\
  \textsuperscript{2}\,Singapore-MIT Alliance for Research and Technology, Singapore\\[3pt]
  {\fontsize{8.5}{10}\selectfont
   \email{shiyuanzhang@connect.hku.hk}\quad
   \email{can.rong@smart.mit.edu}\quad
   \email{duhy@eee.hku.hk}}\\[4pt]
  \textsuperscript{*}\,Equal Contribution\qquad
  \textsuperscript{\textdagger}\,Project Lead\qquad
  \textsuperscript{\textdaggerdbl}\,Corresponding Author%
}

\begin{document}

\maketitle

\begin{abstract}
Mobile traffic modeling is important for understanding spatial urban functions and corresponding human activity patterns, particularly the spatial heterogeneity. But it can be ignored by evaluations focusing on citywide error-based metrics aggregated across spatial and temporal dimensions, and capturing aggregate scale alone does not establish usefulness for region-level network management and planning within cities. To support these practical applications, we introduce \methodname, an application-oriented benchmark that identifies modeling weaknesses of existing methods and guides the further direction by jointly evaluating modeling quality, especially the spatial context-related heterogeneity and decision utility. We achieve these through spatial reference and dispersion checks, five complementary evaluation perspectives, and five operational decision tasks. Specifically, our evaluation across 12 models and three cities reveals that 15 of 24 eligible main generation runs retain less than 5\% of observed region-mean dispersion and 19 yield energy policies approximately no better than inaction. These findings motivate explicit evaluation of spatial heterogeneity for practical applications, and the operational value of controllability through spatial context remains an open question.

\end{abstract}

\section{Introduction} \label{sec:intro}
Human activities are spatially heterogeneous because different areas within a city serve different functions~\citep{yuan2012discovering, louail2014mobile, gonzalez2008mobility, rong2026global}. For example, people live in residential areas, seek entertainment and shop in leisure districts, and work in employment areas~\citep{yuan2012discovering, louail2014mobile}. These different activities generate distinct demands for mobile network services~\citep{zhang2026umask, chai2024kgdiff, mishra2022second}. Understanding this relation can help mobile service providers optimize resource allocation, improve service quality, and reduce cost~\citep{marquez2017not, zhang2023deep, zhang2026reconstruction}. For subsequent research, a common evaluation protocol can help identify which traffic properties need improvement and guide model selection for the intended network application.

Existing works use multimodal urban contextual information, including socioeconomics, satellite imagery, points of interest~(POIs), functional-region semantics, and spatial relations, to profile urban regions and guide traffic generation or prediction~\citep{xu2021spectragan,chai2025stkdiff,chai2025uomo,zhang2025lsdm,wang2026mobilellm,zhang2026netspatial}. These models are typically evaluated by comparing their outputs with observed data and aggregating errors across regions and time into city-level scores~\citep{chai2024opendiff, chai2025stkdiff, wen2023diffstg, gneiting2011making}. MAE averages absolute deviations and RMSE their root mean square.
However, when training and evaluation are driven primarily by average error, models tend to prioritize prevalent patterns over the distinctive demands of a small number of critical regions, risking mode collapse in generative modeling~\citep{srivastava2017veegan, metz2016unrolled, salimans2016improved, kong2024high, fan2026generative}. In mobile traffic modeling, such a failure can manifest spatially as overly homogenized demand patterns across regions with different urban functions, which we refer to as spatial mode collapse~\citep{yang2021delving, steininger2021density, xu2016understanding}. Recent cellular traffic generation approaches increasingly adopt spatio-temporal diffusion models to better capture complex traffic distributions and spatio-temporal dependencies~\citep{liu2025spatio, chai2025stkdiff}. Although ZoomDiff reports Spatial RMSE on time-averaged grid demand and STContext stratifies errors by region~\citep{qi2025zoomdiff,chen2025stcontext}, a complementary need is to connect these checks with retained regional differentiation, geographic allocation relative to uniform shares, and decision value.
This limitation has direct operational implications: a small number of critical regions, such as major commercial districts, may experience high traffic volumes and substantial demand fluctuations, so misrepresenting their patterns can lead to inefficient capacity provisioning, resource allocation, and congestion management~\citep{chai2026mcdiff,chai2025uomo,wu2015energy,bega2019deepcog,11555639,wan2026neuralemu}. Evaluation must therefore go beyond overall fidelity to explicitly assess whether demand patterns associated with regional functions are preserved and whether preserving this spatial heterogeneity translates into practical value for region-level network management and planning, without sacrificing accuracy elsewhere~\citep{elmachtoub2022spo, mandi2024dfl, maierhein2024metrics, liang2023helm, feng2025citybench}. Table~\ref{tab:coverage} summarizes which evaluation dimensions representative mobile traffic studies report.

To achieve this goal, we introduce \methodname, an application-oriented benchmark for mobile traffic generation and forecasting that evaluates overall modeling quality, with a focus on whether model outputs preserve spatial heterogeneity and support practical decisions. \textbf{At the modeling level}, we distinguish the preservation of regional variation from the accuracy of spatial allocation. We introduce the Spatial Dispersion Ratio~($\mathrm{SDR}$) to quantify how much of the observed relative variation in regional mean traffic is preserved in model outputs.
SDR is the modeled-to-observed coefficient-of-variation ratio. Values near zero indicate strong homogenization and near one comparable relative dispersion.
Complementing $\mathrm{SDR}$, $\mathrm{SAD}^{\star}$ calibrates spatial allocation error (the geographic Wasserstein distance between regional demand shares) against a city-specific blindness floor: the score assigned to uniform regional shares, determined by the observed demand distribution and urban geography.
$\mathrm{SAD}^{\star}$ divides this error by the uniform reference. Values below one indicate improvement.
This reference makes explicit how a model's spatial error compares with that of an output whose regional mean demand is entirely undifferentiated, rather than treating a small numerical error as sufficient evidence of preserved spatial structure. Together, the two measures assess allocation accuracy alongside the extent of regional homogenization. We further develop PENTAD, a suite of five complementary metrics, grounded in a decomposition of the mean traffic field into overall volume (LBE, relative absolute total-volume error), temporal distribution (TPD, temporal-share Jensen-Shannon divergence), spatial distribution, and region-time interactions (CLE, total variation after marginal balancing), with a fifth evaluation perspective capturing fluctuations across time windows (DLD, Wasserstein distance between mean-normalized fluctuation laws). This structure helps distinguish different sources of mismatch that an overall error score can obscure. \textbf{To assess practical value}, we use five downstream tasks—capacity planning, energy saving, resource allocation, congestion warning, and training with synthetic data—with clearly defined losses and reference policies to measure the benefits and costs of using models.

Overall, we benchmark 12 mobile traffic models: eight for generation and four for forecasting. These include statistical and spatial baselines, GAN-based models, diffusion models, and Transformer-based models. Each model is evaluated in three cities: New York City~(NYC), Washington, D.C.~(DC), and Baltimore~(BM), yielding 24 evaluations for generation and 12 for forecasting. In 15 of the 24 generation evaluations, the generated traffic retains less than 5\% of the observed relative variation in regional mean traffic, indicating substantial spatial homogenization. In contrast, the four forecasting models preserve substantially more regional variation, with three-city mean SDR ranging from 0.867 to 1.011. Across the 24 generation evaluations, the conventional metrics examined show only weak rank correlations with $\mathrm{SDR}$ ($|\rho| \leq 0.33$), indicating that their scores provide limited insight into the loss of regional variation. The downstream tasks reveal further limitations: in 19 of the 24 generation evaluations, the resulting energy-saving policies perform approximately no better than keeping all cells active. Model rankings also differ across accuracy metrics and operational tasks, showing that lower aggregate error does not consistently correspond to better decisions. Together, these findings highlight the need to evaluate both the preservation of spatial heterogeneity and task-specific decision value, rather than relying on overall accuracy alone.

In a nutshell, the contributions of this work can be summarized as follows.
\begin{itemize}[leftmargin=*]
    \item We introduce \methodname, an application-oriented benchmark for mobile traffic generation and forecasting that evaluates spatial heterogeneity alongside overall modeling quality. It further assesses practical value through five downstream tasks.
    \item We systematically evaluate eight generation models and four forecasting models. Evaluating each model across three major cities in the U.S., allowing us to compare their strengths and limitations across modeling quality and downstream performance.
    \item Our findings reveal that, although many evaluated models incorporate spatial context, substantial gaps remain in preserving regional heterogeneity and supporting practical decisions. These findings highlight the need to improve spatial fidelity in terms of regional distinctness and task-specific utility beyond only aggregate accuracy.
\end{itemize}
Aligned data, validation partitions, and reusable output archives are detailed in Appendix~\ref{apdx:curation}.

\section{Preliminaries}
\label{sec:related}

\subsection{Notations and Problem Definitions} \label{sec:pre}
In this section, we introduce the problem formulation of mobile traffic modeling, from both generation and prediction perspectives.

\begin{definition}[Urban Regions]
    A city is represented by a set of $R$ regions, $\mathcal{R} = \{r_1, \ldots, r_R\}$. Each region is a spatial unit at which mobile network traffic is recorded.
\end{definition}

\begin{definition}[Regional Spatial Context]
    Regional spatial context, denoted by $\mathcal{C}$, describes the characteristics of urban regions and the relations among them. In this work, the available context includes geographic coordinates, population distributions, points of interest, and a regional knowledge graph with pretrained embeddings, which is described in Appendix~\ref{apdx:KG}.
\end{definition}

\begin{definition}[Mobile Traffic]
Let $X[w,r,t] \geq 0$ denote the mobile traffic observed in region $r$ at hour $t$ of time window $w$. Traffic observations over $W$ windows, $R$ regions, and $H$ hours per window form a tensor
\vspace{-0.2cm}
\begin{equation}
    X \in \mathbb{R}_{\geq 0}^{W \times R \times H}.
\end{equation}
We write $X_w \in \mathbb{R}_{\geq 0}^{R \times H}$ for the region-time field within a single window and use $\widehat{X}$ to denote model outputs. The mean traffic field across windows is
\vspace{-0.3cm}
\begin{equation}
    \bar{X}[r,t] = \frac{1}{W}\sum_{w=1}^{W} X[w,r,t],
\end{equation}
\vspace{-0.4cm}
which describes the average traffic level in each region at each relative hour of the window.
\end{definition}

\textsc{Problem 1.}
\textit{\textbf{Mobile Traffic Generation.}}
Given observed training traffic and regional spatial context $\mathcal{C}$, the task is to learn a conditional traffic distribution and generate region--time fields:
\begin{equation}
    \widehat{X}_w
    \sim p_{\theta}^{\mathrm{gen}}(\,\cdot \mid \mathcal{C}),
    \qquad
    \widehat{X}_w
    \in \mathbb{R}_{\geq 0}^{R \times H_{\mathrm{gen}}},
\end{equation}
where $\theta$ denotes the model parameters and $H_{\mathrm{gen}}$ is the generation window length. The goal is to reproduce the spatial and temporal patterns of observed traffic, including differences across regions and variation across windows.

\medskip
\textsc{Problem 2.}
\textit{\textbf{Mobile Traffic Prediction.}}
Given an observed traffic history $X_w^{\mathrm{hist}} \in \mathbb{R}_{\geq 0}^{R \times H_{\mathrm{in}}}$ and available regional spatial context $\mathcal{C}$, the task is to predict traffic over the following $H_{\mathrm{pred}}$ hours. The prediction problem can be expressed through the conditional distribution
\begin{equation}
    p_{\theta}^{\mathrm{pred}}
    \bigl(X_w \mid X_w^{\mathrm{hist}}, \mathcal{C}\bigr),
    \qquad
    X_w \in
    \mathbb{R}_{\geq 0}^{R \times H_{\mathrm{pred}}},
\end{equation}
where $H_{\mathrm{in}}$ is the history length. A model may provide a point forecast or a predictive distribution. Each forecast is associated with a specific observed future window, allowing its regional and temporal predictions to be compared with the corresponding observations.

\subsection{Existing Evaluation and Benchmarks}

Mobile traffic modeling has moved from task-specific forecasting to shared models for generation and prediction~\citep{chai2025uomo, qi2025mobigpt}, and spatiotemporal benchmarks have broadened data coverage and evaluation scope~\citep{tan2023openstl, liu2023largest, chen2025stcontext, martin2026critical}. Existing evaluations already examine spatial performance: ZoomDiff reports Spatial RMSE on time-averaged grid demand~\citep{qi2025zoomdiff}, and STContext reports errors for central and non-central regions~\citep{chen2025stcontext}. \methodname complements these analyses by separately measuring retained regional dispersion and geographic demand-share error relative to uniform allocation, alongside structural diagnostics and decision utility. Urban representation learning characterizes regional differences from multimodal data and spatial relations, and its benchmarks test the learned representations through downstream prediction and spatial generalization~\citep{hao2025urbanvlp, sun2026urbanverse, wu2024torchspatial, moska2025obsr, liu2026cityrep}. These benchmarks evaluate spatial representations, while our evaluation concerns the resulting mobile traffic fields. Appendix~\ref{apdx:related} and Table~\ref{tab:spatial_detail} detail the comparison.

\begin{table*}[t]
\centering
\scriptsize
\renewcommand{\arraystretch}{1.08}
\setlength{\tabcolsep}{1pt}
\newcolumntype{Y}{>{\centering\arraybackslash}X}
\newcolumntype{Z}{>{\columncolor{black!5}\centering\arraybackslash}X}
\newcommand{\ourscope}[1]{\shortstack{\cmark\\[-0.4ex]\textnormal{#1}}}
\vspace{-0.2cm}
\caption{A comparison of evaluation scope in representative mobile traffic works.}
\label{tab:coverage}
\vspace{-1mm}
\begin{tabularx}{\textwidth}{@{}l*{4}{Y}Z Y Z@{}}
\toprule
\textbf{Work} &
\multicolumn{2}{c}{\textbf{Fidelity}} &
\multicolumn{3}{c}{\textbf{Structure}} &
\textbf{Operational value} &
\textbf{Spatial audit} \\
\cmidrule(r){2-3}\cmidrule(r){4-6}\cmidrule(l){7-7}\cmidrule(l){8-8}
& \shortstack{\textbf{Numerical}\\\textbf{agreement}} &
  \shortstack{\textbf{Distributional}\\\textbf{agreement}} &
  \shortstack{\textbf{Temporal}\\\textbf{profile}} &
  \shortstack{\textbf{Spatial}\\\textbf{allocation}} &
  \shortstack{\textbf{Cross-window}\\\textbf{variation}$^{\dagger}$} &
  \shortstack{\textbf{Decision}\\\textbf{utility}} &
  \shortstack{\textbf{Regional}\\\textbf{collapse}$^{\dagger}$} \\
\midrule
OpenDiff~\citep{chai2024opendiff} & \pmark & \pmark &  &  &  & \pmark &  \\
KG-Diff~\citep{chai2024kgdiff} & \pmark & \pmark & \pmark &  &  &  &  \\
CANDLE~\citep{qi2024candle} & \pmark & \pmark &  &  &  & \pmark &  \\
STK-Diff~\citep{chai2025stkdiff} & \pmark & \pmark & \pmark & \pmark &  & \pmark &  \\
UoMo~\citep{chai2025uomo} & \pmark & \pmark &  &  &  & \pmark &  \\
MobiGPT~\citep{qi2025mobigpt} & \pmark & \pmark &  &  &  &  &  \\
MCDiff~\citep{chai2026mcdiff} & \pmark & \pmark &  & \pmark &  & \pmark &  \\
ZoomDiff~\citep{qi2025zoomdiff} & \pmark &  &  & \pmark &  &  &  \\
MobiFM~\citep{chai2026mobifm} & \pmark &  &  &  &  & \pmark &  \\
\midrule
\textbf{\methodname} &
\ourscope{LBE} &
\ourscope{distribution} &
\ourscope{TPD} &
\ourscope{SAD and CLE} &
\ourscope{DLD} &
\ourscope{five tasks} &
\ourscope{SDR and floor} \\
\bottomrule
\end{tabularx}
\vspace{-1mm}
\end{table*}

\section{Motivation and Practical Use} \label{sec:motivation}

An evaluation benchmark should help researchers decide what to improve and which model to use. For model development, separate measures of traffic level, regional differentiation, allocation, and temporal behavior make failure modes interpretable. Researchers can use these diagnostics to design controlled ablations and assess targeted changes, as illustrated by the perturbation analysis (Appendix~\ref{apdx:perturb}).

For model selection, accuracy and operational outcomes answer complementary questions. Comparing candidates with simple policies under explicit costs and spatial requirements reveals when model outputs add decision value. The warning-policy comparisons and operating analyses illustrate this workflow (Appendices~\ref{apdx:g4_extended} and~\ref{apdx:operating_sensitivity}).

A shared data and evaluation protocol makes these analyses reusable. Aligned traffic and context, indexed windows, documented partitions, and stored model outputs allow subsequent work to compare changes under common inputs and decision rules (Appendix~\ref{apdx:curation}). The resulting evidence connects improvements in modeled traffic to their relevance for network applications.

\vspace{-0.2cm}
\section{Methodology} \label{sec:method}
\begin{figure}[t]
\centering
\includegraphics[width=\textwidth]{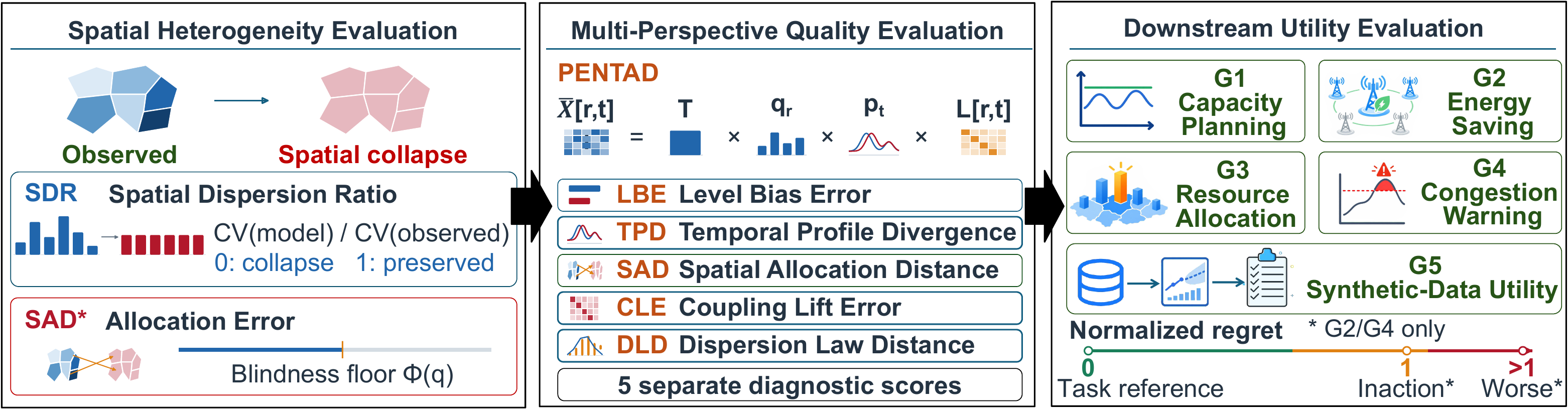}
\caption{An overview of the framework of our NetSpace-Bench.}
\vspace{-0.4cm}
\label{fig:framework}
\end{figure}

\vspace{-0.2cm}
In this section, we present the three components of \methodname (Figure~\ref{fig:framework}): spatial heterogeneity evaluation (Section~\ref{sec:spatial_evaluation}), multi-perspective quality evaluation (Section~\ref{sec:quality_evaluation}), and downstream utility evaluation (Section~\ref{sec:utility_evaluation}), which measures the benefits and costs of model outputs through explicit losses and task-specific references~\citep{gneiting2007strictly, elmachtoub2022spo}.

\vspace{-0.2cm}
\subsection{Spatial Heterogeneity Evaluation} \label{sec:spatial_evaluation}
\vspace{-0.2cm}
Preserving regional variation and accurately allocating traffic across regions are related but distinct requirements: a model may reproduce the amount of regional variation while placing high demand in the wrong regions. We therefore assess the two properties separately and interpret allocation error against a city-specific reference.

\vspace{-0.4cm}

\paragraph{Preservation of regional variation.} Let $\mu_r=H^{-1}\sum_{t=1}^{H}\bar{X}[r,t]$ be the observed mean traffic of region $r$, and $\widehat{\mu}_r$ its counterpart computed from the mean field of model outputs. For fields with positive total traffic, the \textit{Spatial Dispersion Ratio}~(SDR) is
\begin{equation}
    \mathrm{SDR}=\frac{\operatorname{CV}_r(\widehat{\mu}_r)}{\operatorname{CV}_r(\mu_r)},
    \qquad
    \operatorname{CV}_r(z_r)=\frac{\operatorname{sd}_r(z_r)}{|\operatorname{mean}_r(z_r)|},
    \label{eq:sdr}
\end{equation}
where the standard deviation and mean are taken across regions, which removes the effect of overall traffic scale. SDR near zero indicates nearly uniform regional means, and SDR near one a similar degree of relative variation to the observations; values above one indicate greater variation, not necessarily better accuracy~\citep{willmott2006use, hodson2022root}. SDR does not establish whether the remaining differences are assigned to the correct regions.

\vspace{-0.4cm}

\paragraph{Accuracy of spatial allocation.} To evaluate where traffic is allocated independently of its volume, we normalize regional means into shares $q_r=\mu_r/\sum_{j}\mu_j$ and $\widehat{q}_r=\widehat{\mu}_r/\sum_{j}\widehat{\mu}_j$ and measure their 1-Wasserstein distance~\citep{villani2009optimal, rubner2000emd},
\begin{equation}
    \mathrm{SAD}(\widehat{X},X)=W_1(\widehat{q},q;D)=\min_{\pi\in\Pi(\widehat{q},q)}\sum_{r,r'}\pi_{rr'}D_{rr'},
    \label{eq:sad}
\end{equation}
where $D_{rr'}$ is the haversine distance between regions $r$ and $r'$, and $\Pi(\widehat{q},q)$ contains nonnegative transport plans with marginals $\widehat{q}$ and $q$. SAD is computed by linear programming and reported in kilometers, so allocating demand to a nearby region costs less than allocating it to a distant one.

\vspace{-0.4cm}

\paragraph{A city-specific reference for spatial error.} The magnitude of SAD depends on both the observed demand distribution and the city's geography. To make it interpretable, consider a spatially blind output $\widehat{X}[w,r,t]=a[w,t]$, which assigns the same time series to every region. Its regional shares are necessarily uniform, $u=(1/R,\ldots,1/R)$, giving
\begin{equation}
    \mathrm{SAD}(\widehat{X},X)=W_1(u,q;D)=:\Phi(q).
    \label{eq:blindness_floor}
\end{equation}
All such outputs therefore receive the same spatial score, regardless of their temporal pattern or overall volume; the same fixed-reference property holds for any share-based discrepancy $d$ with finite $d(u,q)$. We call $\Phi(q)$ the \textit{blindness floor}: a reference for uniform allocation, not a lower bound on the error of all models. We compute it for each city and report the floor-normalized spatial error
\begin{equation}
    \mathrm{SAD}^{\star}=\frac{\mathrm{SAD}(\widehat{X},X)}{\Phi(q)},\qquad \Phi(q)>0,
    \label{eq:sad_normalized}
\end{equation}
where values below, equal to, or above one indicate lower, equal, or higher allocation error than uniform allocation; the normalization is dimensionless and preserves model rankings within each city. Appendix~\ref{apdx:floors} locates $\Phi(q)$ within the attainable error range. We report SDR and $\sads$ together rather than combining them: matching the uniform reference does not prove spatial blindness, just as matching observed dispersion does not prove accurate allocation, and both concern aggregate regional demand, whose region-specific time patterns are examined in Section~\ref{sec:quality_evaluation}.

\vspace{-0.2cm}
\subsection{Multi-Perspective Quality Evaluation} \label{sec:quality_evaluation}
\vspace{-0.2cm}

\textbf{PENTAD.} Five separately reported metrics assess volume (LBE), temporal shares (TPD), spatial allocation (SAD), coupling (CLE), and cross-window fluctuations (DLD).

Beyond regional mean demand, mobile traffic also varies over time and across observation windows. We therefore develop PENTAD, which assesses traffic from five complementary perspectives organized by a decomposition of the mean field. For a field with positive total traffic, let $T=\sum_{r,t}\bar{X}[r,t]$ be its total traffic, $P[r,t]=\bar{X}[r,t]/T$ its joint region--time distribution, and $q_r=\sum_t P[r,t]$ and $p_t=\sum_r P[r,t]$ its spatial and temporal shares. On cells where $q_r p_t>0$,
\begin{equation}
    \bar{X}[r,t]=T\,q_r\,p_t\,L[r,t],
    \qquad
    L[r,t]=\frac{P[r,t]}{q_r p_t},
    \label{eq:mean_field_decomposition}
\end{equation}
where the lift $L[r,t]$ describes the region--time interaction and equals one when the joint share matches the product of the marginal shares. With $\widehat{T}$, $\widehat{P}$, $\widehat{q}$, and $\widehat{p}$ defined analogously for model outputs, the four factors motivate the first four perspectives, and the fifth examines the fluctuations across windows that the mean field does not retain (full definitions in Appendix~\ref{apdx:pentad}).

\textbf{Level Bias Error (LBE).} $\mathrm{LBE}=|\widehat{T}-T|/T$ captures over- or underestimation of total demand, independently of how it is distributed; we also retain its signed counterpart, since the two directions of error have different operational consequences.

\textbf{Temporal Profile Divergence (TPD).} TPD is the Jensen--Shannon divergence (base 2) between the temporal shares $p$ and $\widehat{p}$~\citep{lin1991divergence}. It evaluates when citywide demand occurs, independently of total volume and of spatial reallocations that preserve the citywide temporal profile.

\textbf{Spatial Allocation Distance (SAD).} SAD (Equation~\eqref{eq:sad}) compares regional shares under geographic transport costs after removing differences in total volume; we report its normalized form $\sads$ (Equation~\eqref{eq:sad_normalized}) together with SDR (Section~\ref{sec:spatial_evaluation}).

\textbf{Coupling Lift Error (CLE).} CLE is the total-variation distance between mean-field distributions after balancing their spatial and temporal marginals to uniform. Uniform-mixture regularization with $\delta=10^{-9}$ extends the construction to nonnegative fields. Appendix~\ref{apdx:cle_nonnegative} specifies the zero-field convention, projection, invariance properties, and numerical sensitivity.

\textbf{Dispersion Law Distance (DLD).} DLD averages one-dimensional Wasserstein distances between cross-window fluctuations normalized by their respective cell means. Region--hour cells with both means above $10^{-12}$ receive equal weights, and active-cell coverage is reported. Appendix~\ref{apdx:dld_explicit} provides the explicit formula, zero-mean convention, scale-invariance proof, and verification. Across 36 model-city comparisons, it has complete active-cell coverage in 33, and CLE rankings within each city remain unchanged across $\delta\in[10^{-12},10^{-6}]$ (Appendices~\ref{apdx:dld_explicit} and~\ref{apdx:cle_nonnegative}).

Where defined, all five scores are zero for identical fields and increase with the discrepancy. We report them separately rather than as a composite; the decomposition motivates complementary perspectives without implying that five scalar scores fully describe the traffic field.

\subsection{Downstream Utility Evaluation} \label{sec:utility_evaluation}
Beyond modeling quality, we evaluate whether model outputs support network decisions~\citep{elmachtoub2022spo, mandi2024dfl}. Each task applies a fixed decision rule to model outputs, selects actions on a decision block of test windows, and pays the task loss on a disjoint evaluation block; the same rule applied to observed traffic defines the reference policy. The five tasks cover complementary operational needs (details in Appendix~\ref{apdx:tasks}):
\begin{itemize}
    \item \textbf{G1 Capacity planning.} Each region is provisioned at the $\alpha$-quantile of its modeled demand~\citep{koenker1978regression}, and the loss $\lambda_{\mathrm{u}}(y-c)_{+}+\lambda_{\mathrm{o}}(c-y)_{+}$ charges unmet and unused capacity asymmetrically.
    \item \textbf{G2 Energy saving.} A region-hour is put to sleep when its normalized modeled load falls below the threshold implied by the energy-versus-SLA loss; keeping all cells active is the inaction baseline.
    \item \textbf{G3 Resource allocation.} In each hour, resources go to the $k$ regions with the highest modeled demand, and the loss is the peak demand left uncovered.
    \item \textbf{G4 Congestion warning.} An alarm is raised when modeled demand reaches or exceeds the congestion threshold estimated from observed decision data. The loss combines the fraction of missed exceedance severity and the false-alarm fraction. We compare all models with always-alert and never-alert policies, and report event recognition and incremental cost saving together.
    \item \textbf{G5 Synthetic-data utility.} A ridge next-day forecaster is trained on model outputs and tested on real traffic (TSTR)~\citep{esteban2017real}; the reference is the same forecaster trained on real data.
\end{itemize}
We report each task's regret relative to its reference,
\begin{equation}
    \mathrm{Regret}_j=\frac{C^{\mathrm{model}}_j-C^{\mathrm{ref}}_j}{Z_j},\qquad
    Z_j=\begin{cases}|C^{\mathrm{ref}}_j|, & j\in\{1,3,5\},\\ C^{\mathrm{base}}_j-C^{\mathrm{ref}}_j, & j\in\{2,4\},\end{cases}
    \label{eq:regret}
\end{equation}
where energy saving and congestion warning use range normalization because their reference costs can change sign or be zero; for these two tasks, 0 matches the reference and 1 matches inaction. Lower is better, and the five regrets are reported separately.

\section{Benchmark Evaluation} \label{sec:exp}

\subsection{Experimental Setup}

\textbf{Datasets.} We use hourly regional mobile traffic and the regional spatial context of Section~\ref{sec:pre} for New York City (NYC), Washington, D.C. (DC), and Baltimore (BM). Regions are split spatially into disjoint training, validation, and test sets, with 61, 59, and 210 test regions that are never seen during training (Appendix~\ref{apdx:data}). Generation samples are exchangeable 168-hour weekly windows, and forecasting samples are 84-hour horizons paired with their history. We curate aligned traffic and context, derive validation regions within the upstream training partition, and index windows and model outputs for reuse (Appendix~\ref{apdx:curation}).

\textbf{Models.} The eight generation models are the baselines SeasonalMean and GeoKNN~\citep{kanevski2008machine}, the recurrent GAN 5GT-GAN~\citep{pandey20235gt}, the diffusion models KG-Diff~\citep{chai2024kgdiff}, MCDiff~\citep{chai2026mcdiff}, STK-Diff~\citep{chai2025stkdiff}, and ZoomDiff~\citep{qi2025zoomdiff}, and the diffusion-Transformer foundation model MobiGPT~\citep{qi2025mobigpt}; the four forecasting models are LastDay~\citep{zhu2017deep}, DiffSTG~\citep{wen2023diffstg}, PatchTST~\citep{nie2023patchtst}, and MobiFM~\citep{chai2026mobifm}.
Implementations are labeled as adapted author-released code (AR), paper-based reproductions (PF), or benchmark-native baselines (BN). Five of the six learned generation models use paper-based implementations. Appendix~\ref{apdx:models} specifies the original mechanisms, evaluated adaptations, shared comparison controls, and method-specific checkpoint rules. One additional model, which copied target-region traffic into a conditioning channel, is excluded. MobiGPT and ZoomDiff show $45.3$--$91.6\%$ reductions from the first recorded validation objective to the selected minimum (Appendix~\ref{apdx:models}).

\textbf{Evaluation protocol.} Generation RMSE compares mean profiles, whereas forecasting RMSE compares paired future horizons. Both tracks use the structural diagnostics defined in Sections~\ref{sec:spatial_evaluation} and~\ref{sec:quality_evaluation}, and are reported separately. Each decision task selects actions on one block of test windows and measures cost on a disjoint block. For comparison, we also compute eight conventional metrics: MAE, RMSE, sMAPE, peak error, congestion miss cost, capacity-planning regret (as defined in prior work, distinct from G1), hotspot migration distance, and volatility error (Appendix~\ref{apdx:metrics}). Full details are given in Appendix~\ref{apdx:setup}.

\vspace{-0.2cm}
\subsection{Do models preserve spatial heterogeneity?} \label{sec:exp_spatial}
\vspace{-0.2cm}

\begin{figure}[t]
\begin{center}
\vspace{-0.2cm}
\includegraphics[width=0.98\textwidth]{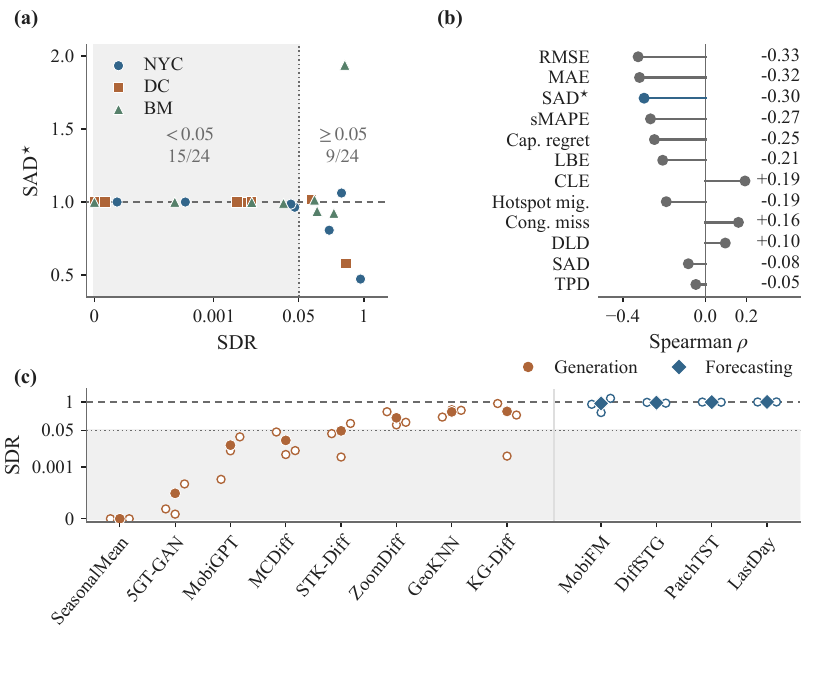}
\end{center}
\vspace{-1.3cm}
\caption{Preservation of spatial heterogeneity.}
\vspace{-0.4cm}
\label{fig:spatial}
\end{figure}

\begin{table}[t]
\caption{Main results as three-city means per model.}
\vspace{-0.4cm}
\label{tab:main}
\begin{center}
\scriptsize
\setlength{\tabcolsep}{2.5pt}
\resizebox{\textwidth}{!}{%
\begin{tabular}{llrrrrrrrrrrrr}
\toprule
& & & & \multicolumn{5}{c}{PENTAD ($\downarrow$)} & \multicolumn{5}{c}{Decision regret ($\downarrow$)} \\
\cmidrule(lr){5-9} \cmidrule(lr){10-14}
Model & Src & RMSE & SDR & LBE & TPD & $\mathrm{SAD}^{\star}$ & CLE & DLD & Cap. & Ener. & Alloc. & Warn. & TSTR \\
\midrule
\multicolumn{14}{l}{\textit{Generation (168-hour weekly windows, exchangeable)}} \\
SeasonalMean & BN & 55.8 & 1.6e-16 & 0.16 & 0.010 & 1.000 & 0.129 & 0.477 & 3.01 & 1.013 & 0.629 & 0.965 & 2.32 \\
5GT-GAN & AR & 1,534 & 6.1e-5 & 52.90 & 0.067 & 1.000 & 0.129 & 0.476 & 25.54 & 1.000 & 0.631 & 0.090 & 71.29 \\
ZoomDiff & PF & 366.1 & 0.187 & 12.39 & 0.074 & 1.006 & 0.132 & 0.941 & 29.24 & 1.022 & 0.599 & 0.670 & 1.01 \\
MobiGPT & PF & 885.1 & 0.010 & 34.09 & 0.069 & 0.998 & 0.129 & 0.370 & 22.09 & 1.000 & 0.578 & 0.099 & 17.39 \\
MCDiff & PF & 787.3 & 0.017 & 30.59 & 0.067 & 0.987 & 0.132 & 0.327 & 35.49 & 1.000 & 0.555 & 0.253 & 38.13 \\
STK-Diff & PF & 1,210 & 0.047 & 47.73 & 0.069 & 1.000 & 0.129 & 0.439 & 24.48 & 1.000 & 0.574 & 0.090 & 36.03 \\
GeoKNN & BN & 72.8 & 0.352 & 0.79 & 0.005 & 1.108 & 0.127 & 0.477 & 2.51 & 0.904 & 0.461 & 0.597 & 0.54 \\
KG-Diff & PF & 3,022 & 0.370 & 123.38 & 0.056 & 0.798 & 0.129 & 0.263 & 141.58 & 0.828 & 0.439 & 0.300 & 146.40 \\
\midrule
\multicolumn{14}{l}{\textit{Forecasting (84-hour paired horizons)}} \\
MobiFM & AR & 50.8 & 0.867 & 0.70 & 0.014 & 1.134 & 0.237 & 0.351 & 1.81 & 0.973 & 0.070 & 0.288 & 1.08 \\
DiffSTG & AR & 38.4 & 0.939 & 0.07 & 0.012 & 0.061 & 0.105 & 0.203 & 0.24 & 0.180 & 0.015 & 0.240 & 0.18 \\
PatchTST & AR & 27.7 & 0.995 & 0.01 & 0.002 & 0.040 & 0.091 & 0.213 & 0.13 & 0.058 & 0.007 & 0.119 & 0.15 \\
LastDay & BN & 44.1 & 1.011 & 0.04 & 9.3e-4 & 0.036 & 0.024 & 0.080 & 0.00 & $-0.002$ & $-1.3$e-4 & 0.173 & 0.28 \\
\bottomrule
\end{tabular}}
\end{center}
\end{table}

\textbf{Regional variation collapses in generation but is largely preserved in forecasting.} In 15 of the 24 generation evaluations, SDR is below 0.05: the output retains less than 5\% of the observed relative dispersion of regional mean traffic. Five of the eight generation models have a three-city mean SDR below this threshold, and ZoomDiff, GeoKNN, and KG-Diff retain a substantial share of regional variation, with mean SDR of 0.187, 0.352, and 0.370 (Table~\ref{tab:main} and Figure~\ref{fig:spatial}c; details of both are given in Appendix~\ref{apdx:figdetails}). In contrast, the four forecasting models have mean SDR between 0.867 and 1.011, and no forecasting evaluation falls below 0.05. Most of the collapsed generation models are conditioned on spatial context, yet in the present implementations this context leaves no visible difference in regional means. Per-city results are given in Appendix~\ref{apdx:percity}, and sanity checks confirming that the collapse is not an evaluation artifact in Appendix~\ref{apdx:analysis}.

\textbf{Collapsed outputs sit at the uniform-allocation reference, which raw spatial error does not reveal.} The 15 low-SDR evaluations have $\sads$ between 0.964 and 1.002, within 3.6\% of the uniform-allocation reference (Figure~\ref{fig:spatial}a). On the raw scale this is hard to see, because the reference occupies only 6.6\%, 17.5\%, and 24.7\% of the attainable SAD range in BM, NYC, and DC (Appendix~\ref{apdx:floors}), so an output with no regional differentiation looks acceptable. SDR and $\sads$ are also not interchangeable: an output can preserve dispersion while placing it in the wrong regions, or align with the observed pattern while retaining almost no dispersion (examples in Appendix~\ref{apdx:percity}).

\textbf{Aggregate error rankings can favor spatially homogeneous outputs.} Across the 24 generation evaluations, the conventional metrics in Figure~\ref{fig:spatial}b have absolute Spearman correlations~\citep{spearman1961proof} with SDR of at most 0.33. Normalizing SAD by the city-specific reference changes its correlation with SDR from $-0.08$ to $-0.30$. The most direct evidence is the uniform baseline itself: SeasonalMean, which assigns the same profile to every region, achieves the lowest generation RMSE in all three cities, ahead of every learned model. Selecting or tuning models by these metrics would therefore favor outputs that are homogeneous across regions. Table~\ref{tab:perturb_comparison} complements these model results with a controlled comparison against grouped errors and existing spatial checks.

\vspace{-0.2cm}
\subsection{Where does modeling quality break down?} \label{sec:exp_quality}
\vspace{-0.2cm}

\begin{figure}[t]
    \begin{center}
    \vspace{-0.4cm}
    \includegraphics[width=0.98\textwidth]{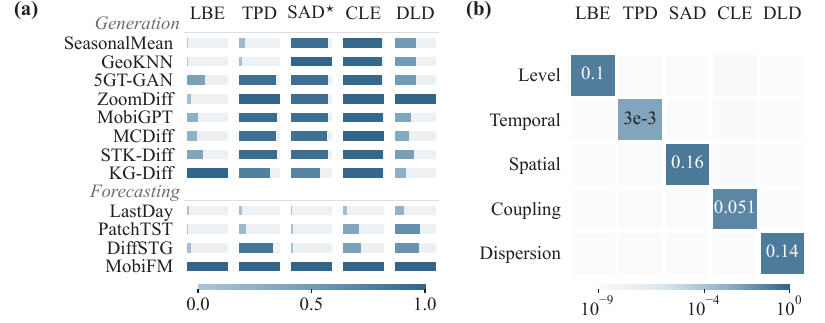}
    \end{center}
    \vspace{-0.3cm}
    \caption{PENTAD scores of all models (a) and responses to RMSE-matched perturbations (b).}
    \vspace{-0.3cm}
    \label{fig:pentad}
\end{figure}

\textbf{Generation errors concentrate in total volume.} The six learned generators have three-city mean LBE values ranging from 12.39 to 123.38, compared with 0.16 for SeasonalMean and 0.79 for GeoKNN (Table~\ref{tab:main} and Figure~\ref{fig:pentad}a; details in Appendix~\ref{apdx:figdetails}). TPD is small for all models, so the citywide temporal profile is learned. In contrast, $\sads$ and CLE hardly separate the models: $\sads$ stays near the uniform reference for the collapsed models (Section~\ref{sec:exp_spatial}), and CLE lies between 0.127 and 0.132 for all eight generation models. DLD ranges from 0.263 for KG-Diff to 0.941 for ZoomDiff; the two deterministic baselines, which produce no cross-window fluctuation, score 0.477. In short, these models learn \emph{when} traffic occurs but not \emph{where} or \emph{how much}, and no model leads on all five perspectives (Appendix~\ref{apdx:analysis}).

\textbf{In forecasting, paired error and mean-field structure rank models differently.} PatchTST has the lowest paired RMSE (27.7), yet LastDay, which repeats the previous day, has the lowest value on four of the five PENTAD perspectives, and MobiFM is the worst on all five despite an SDR of 0.867. A forecaster with low pointwise error can therefore still depart from the observed average structure; a per-model analysis is given in Appendix~\ref{apdx:analysis}.

\textbf{The five perspectives are complementary, but they do not describe the full field.} Across the 24 generation evaluations, the eight conventional metrics have an effective dimension of 2.10 out of 8, and MAE and RMSE rank the models identically, whereas the PENTAD perspectives reach 3.71 out of 5 (Appendix~\ref{apdx:effdim}). When perturbations of the observed field are calibrated to the same RMSE, each changes its targeted perspective by at least $3.0\times10^{-3}$ and the other four by at most $2.1\times10^{-9}$ (Figure~\ref{fig:pentad}b; Appendix~\ref{apdx:perturb}), so PENTAD separates failure modes that RMSE cannot.
Under matched global RMSE, volume scaling and spatial reallocation yield similar regional-mean Spatial RMSE ($8.111\%$ and $7.553\%$, respectively). Volume scaling changes LBE to $0.100007$ while preserving SDR at one and SAD$^{\star}$ near zero. Spatial reallocation leaves LBE near zero but reduces SDR to $0.921028$ and raises SAD$^{\star}$ to $0.102591$. Grouped errors identify the affected demand strata, while the joint responses of LBE, SDR, and SAD$^{\star}$ distinguish total-volume error from changes in regional differentiation and geographic allocation (Table~\ref{tab:perturb_comparison}).
Matching the four mean-field perspectives is not sufficient for decisions: a control field that keeps them fixed but replaces the cross-window fluctuations of the 12 forecasting outputs yields median relative regret gaps of 52\%, 46\%, and 37\% for TSTR, warning, and capacity planning~(Appendix~\ref{apdx:matched}).

\subsection{Do outputs support operational decisions?} \label{sec:exp_decisions}

Figure~\ref{fig:pitfalls}(a) illustrates the role of direct decision evaluation using one regional profile. Both candidates have RMSE $111.6$, but the lower-MAE candidate ($34.5$ versus $105.6$) misses five overload hours while the other misses none. The example shows why we evaluate the decisions induced by model outputs alongside their errors.

\begin{figure}[t]
\begin{center}
\vspace{-0.2cm}
\includegraphics[width=0.98\textwidth]{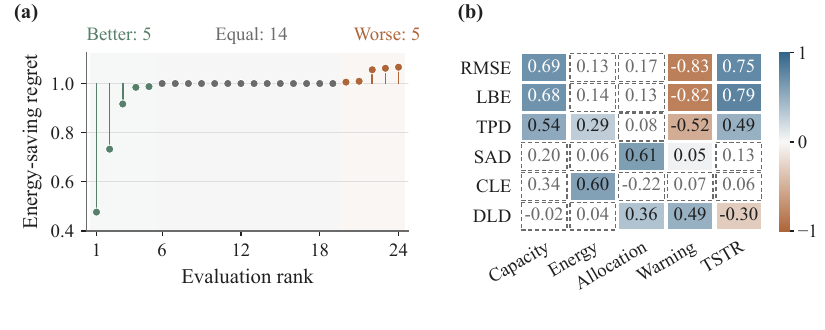}
\end{center}
\vspace{-0.7cm}
\caption{Decision utility of model outputs. In (a), \textit{Equal} denotes regret within $10^{-4}$ of 1.}
\vspace{-0.4cm}
\label{fig:decisions}
\end{figure}

\textbf{Most generation outputs yield decisions no better than inaction.} In 19 of the 24 generation evaluations, the energy-saving regret is at least 0.999, and four models have three-city means that round to 1.000: letting them decide which cells to put to sleep is almost no different from keeping every cell active, and SeasonalMean, at 1.013, is worse than inaction (Table~\ref{tab:main}, Figure~\ref{fig:decisions}a; details in Appendix~\ref{apdx:figdetails}). Only KG-Diff (0.828) and GeoKNN (0.904), the two models with the highest SDR, are clearly below one; we report this association as suggestive, since the evaluation cannot separate the collapse from other differences between models. Capacity and TSTR regrets grow with the volume error: the two baselines with the smallest LBE have capacity regrets of 2.51 and 3.01, whereas the six learned models range from 22.09 to 141.58. Task-by-task results, including why models that overestimate traffic obtain low warning regret, are discussed in Appendix~\ref{apdx:analysis}.

\textbf{Forecasting outputs support most decisions, but preserving regional variation is not sufficient.} PatchTST and DiffSTG have regrets of at most 0.15 and 0.24 across the five tasks. MobiFM retains regional variation (SDR 0.867), yet its level bias of 0.70 brings its energy regret to 0.973, close to inaction, with capacity and TSTR regrets of 1.81 and 1.08 (Appendix~\ref{apdx:analysis}).

\textbf{Rankings change with the task, and which aspect of modeling quality matters depends on the decision.}
At the reference settings, the mean within-city Spearman correlations of generation RMSE with capacity and warning regret are $+0.69$ and $-0.83$, respectively (Figure~\ref{fig:decisions}b). For citywide $q=0.90$, the warning correlation is negative at all tested $\lambda\geq 1$ and positive at all tested $\lambda<1$.
Individual perspectives align with particular decisions: $\sads$ correlates with resource-allocation regret at $+0.61$ and CLE with energy regret at $+0.60$, against $+0.17$ and $+0.13$ for RMSE, and the five regrets have an effective dimension of 3.54 out of 5 (Appendix~\ref{apdx:effdim}). No single score orders all five decisions. These associations suggest a simple correspondence: capacity planning and TSTR are governed mainly by total volume, resource allocation by spatial shares, energy saving by the region--time interaction, and congestion warning by the direction of the volume error. A benchmark should therefore report the perspectives separately, and users should choose the perspective that matches the target decision.

\textbf{Explicit policy references identify useful operating ranges.} The expanded G4 comparison links recognition to incremental cost saving. STK-Diff and 5GT-GAN match always alerting, identifying low regret without added warning value. ZoomDiff has mean regret $0.670$, above the always-alert reference of $0.090$. PatchTST achieves $F_1=0.759$ and balanced accuracy $0.855$, compared with $0.176$ and $0.500$ for always alerting. Its AUROC is $0.976$ and average precision is $0.841$. It reduces always-alert cost by $34.2\%$ in BM and $55.7\%$ in DC at the reference point. In NYC, its cost is $183.0\%$ higher than always alerting, and its three-city mean regret is $0.119$ versus $0.090$ for always alerting. At $q=0.90$, PatchTST improves on always alerting below cost ratios of $3.485$, $23.212$, and $15.336$ in NYC, DC, and BM, respectively. The sensitivity grid spans five event quantiles and nine cost ratios in each city, with citywide and regional thresholds. Across all $135$ citywide-threshold conditions, PatchTST improves on the decision-selected constant in $101$ and LastDay in $128$. Regional thresholds give $55/135$ improvements over the selected constant, revealing the spatial requirements that change model choice. G1--G3 sweeps further support task-specific selection, with LastDay outperforming PatchTST in $14/15$ capacity and resource-allocation comparisons and all $15$ energy comparisons (Appendices~\ref{apdx:g4_extended} and~\ref{apdx:operating_sensitivity}).

\section{Discussion and Conclusion} \label{sec:conclusion}

\textbf{Limitations.} First, the three cities share one upstream data source, which limits external validity. Second, G1--G4 are evaluated across explicit cost and spatial operating ranges, while G5 retains its stated setup. The tasks remain offline proxies for network decisions. Third, PENTAD summarizes selected discrepancies, and equal scores on the four mean-field perspectives do not imply equal distributions.

\textbf{Conclusion.} Reducing errors across regions and time to citywide scores can obscure spatial heterogeneity and decision utility. \methodname evaluates whether regional differences are preserved, where errors arise, and how well outputs support decisions. Most evaluated generators produce nearly uniform regional patterns, and aggregate errors alone provide limited information about retained regional dispersion. Because different decisions depend on distinct aspects of model quality, benchmarks should evaluate both spatial heterogeneity and task-specific utility.

\subsection*{AI Use Statement}
We use generative AI tools to polish the language of the manuscript and enhance its clarity and readability. The authors are responsible for the final content of the paper.

\subsubsection*{Acknowledgments}
This work is supported by the National Natural Science Foundation of China (NSFC) under Grant~No.~62601680. We are also grateful to the Singapore-MIT Alliance for Research and \mbox{Technology (SMART)}.

\clearpage

\appendix
\section{Appendix} \label{sec:appendix}

\subsection{Extended Related Work} \label{apdx:related}

\paragraph{Mobile Traffic Modeling and Evaluation.} Mobile traffic modeling has expanded from task-specific forecasting to shared models for generation and prediction. UoMo~\citep{chai2025uomo} unifies these tasks across cities, while MobiGPT~\citep{qi2025mobigpt} extends shared modeling to multiple mobile-network data types. In the broader spatiotemporal literature, benchmarks have expanded both data coverage and evaluation scope. OpenSTL~\citep{tan2023openstl} standardizes predictive learning across several domains, while LargeST~\citep{liu2023largest} provides multi-year road-sensor data for large-scale traffic forecasting. More recently, STContext~\citep{chen2025stcontext} combines nine crowd-mobility datasets with ten contextual features and evaluates performance under rare conditions and across central and non-central regions. A recent benchmark by \citet{martin2026critical} further questions whether commonly used forecasting datasets adequately distinguish spatial models from strong spatially unaware baselines. These studies provide meaningful spatial and grouped analyses. Regional MAE/RMSE already penalize assigning identical demand to regions with different observed demand; our contribution is to explicitly separate dispersion retention, spatial misallocation, and calibration against the uniform-allocation reference, and to examine them alongside operational consequences. Table~\ref{tab:spatial_detail} expands the spatial-evaluation scope of Table~\ref{tab:coverage} with concrete examples of the analyses reported in prior work.

\begin{center}
\begin{minipage}{\textwidth}
\captionsetup{type=table}
\centering
\scriptsize
\renewcommand{\arraystretch}{1.18}
\setlength{\tabcolsep}{3pt}
\caption{Spatial evaluation functions of grouped errors and existing spatial checks. Papers identify where the corresponding metrics are reported. Checks indicate direct reporting of the stated quantity.}
\label{tab:spatial_detail}
\begin{tabularx}{\textwidth}{@{}XXcccc@{}}
\toprule
Metric and source & Direct assessment & \shortstack{Group\\errors} & \shortstack{Dispersion\\retention} & \shortstack{Spatial\\misallocation} & \shortstack{Uniform\\reference} \\
\midrule
Groupwise RMSE/SMAPE (STContext~\citep{chen2025stcontext}) & Accuracy within central and non-central regions & \cmark & $\times$ & $\times$ & $\times$ \\
Spatial RMSE (ZoomDiff~\citep{qi2025zoomdiff}) & Error in regional mean demand & $\times$ & $\times$ & $\times$ & $\times$ \\
Regional $R^2$ (MCDiff~\citep{chai2026mcdiff}) & Fit of regional mean demand & $\times$ & $\times$ & $\times$ & $\times$ \\
S-JSD (STK-Diff~\citep{chai2025stkdiff}) & Agreement of pooled traffic-value distributions & $\times$ & $\times$ & $\times$ & $\times$ \\
\midrule
\rowcolor{black!4}
\textbf{Ours, grouped errors with SDR and SAD$^{\star}$} & \textbf{Group-specific accuracy and explicit spatial diagnostics} & \cmark & \cmark & \cmark & \cmark \\
\bottomrule
\end{tabularx}
\par\smallskip
\begin{minipage}{\textwidth}
\scriptsize
Grouped errors report accuracy within predefined region groups. Dispersion retention is measured by SDR, the ratio of modeled to observed coefficients of variation of regional mean traffic. SAD$^{\star}$ measures geographic displacement of regional demand shares against the uniform-allocation reference. The comparison concerns spatial evaluation only, and grouped errors are retained alongside our diagnostics.
\end{minipage}
\end{minipage}
\end{center}

Grouped errors summarize accuracy within selected region groups. Spatial RMSE and regional $R^2$ measure fit of regional means, while pooled S-JSD assesses the distribution of traffic values. SDR reports the retained relative regional dispersion, and SAD$^{\star}$ reports geographic demand-share displacement against uniform allocation. These diagnostics complement the group-specific error profiles and regional fit measures by identifying the structural property that a model preserves or changes.

\paragraph{Spatial Context Representation.} Urban representation learning uses multimodal data and spatial relations to characterize regional differences. UrbanVLP~\citep{hao2025urbanvlp} combines satellite imagery, street-view images, and text, while UrbanVerse~\citep{sun2026urbanverse} learns regional representations for transfer across cities and tasks. Corresponding benchmarks increasingly examine spatial bias and generalization alongside predictive accuracy. TorchSpatial~\citep{wu2024torchspatial} introduces LocBench to compare location encoders and explicitly measures geographic bias. OBSR~\citep{moska2025obsr} broadens evaluation to region- and trajectory-level tasks using seven datasets from cities across three continents. CityRep~\citep{liu2026cityrep} unifies heterogeneous urban representations across eight cities and eight tasks, using spatially blocked splits to reduce spatial leakage. These benchmarks evaluate spatial representations through downstream prediction tasks; This work complementarily focuses on the resulting mobile traffic, directly assessing whether regional demand differences are preserved.

\subsection{Details of Regional Knowledge Graph} \label{apdx:KG}

The benchmark provides the regional spatial context of Definition~2, comprising geographic coordinates, population, points of interest, and a regional knowledge graph with pretrained embeddings. This section describes the entities and relations of the graph and the procedure used to obtain the embeddings.
The graph contains two entity types, namely urban regions and points of interest, together with five relation types. \textit{NearBy} links regions within a proximity threshold, \textit{BorderBy} links regions that share a boundary, \textit{SimilarFunc} links regions of similar functional composition, \textit{LocateAt} places a point of interest in a region, and \textit{Cate1Of} assigns a point of interest to its first-level category. The three graphs contain 67{,}418, 33{,}112, and 47{,}884 triples over 26{,}604, 11{,}988, and 16{,}579 entities for NYC, DC, and BM respectively. Each region additionally carries centroid coordinates, a point-of-interest count, population, education level, income, unemployment rate, and crime count. Entity embeddings are pretrained with TuckER~\citep{balavzevic2019tucker} under a cross-entropy objective, and the resulting 32-dimensional vectors are held fixed and shared across models that use graph conditioning, ensuring a consistent graph representation.

\subsection{Datasets} \label{apdx:data}

The three cities come from one upstream source of hourly regional mobile traffic. Each city is divided into regions at which traffic is recorded, and the regions are split spatially into disjoint training, validation, and test sets, so that test regions are never seen during training. Generation samples are 168-hour weekly windows taken at a one-day stride, so a city with $D$ days provides $D-6$ windows; forecasting samples are 84-hour horizons paired with their preceding history, each forecasting sample takes the first 84 hours of a 168-hour window as history and predicts the following 84 hours, so the history and the horizon are of equal length.
Table~\ref{tab:data} lists the sizes, the splits, and the coefficient of variation of observed regional mean traffic on the test regions, which is the denominator of SDR. Models draw on the available coordinates, population, points of interest, and graph embeddings through method-specific interfaces (Appendices~\ref{apdx:KG} and~\ref{apdx:models}).

\begin{table}[ht]
\caption{Datasets. Region splits are disjoint. Windows are 168-hour generation windows at a one-day stride, and the coefficient of variation (CV) is computed over the regional mean traffic of the test regions.}
\label{tab:data}
\begin{center}
\small
\begin{tabular}{lrrrrrrr}
\toprule
City & Days & Regions & Train & Val. & Test & Windows & Region-mean CV \\
\midrule
NYC & 182 & 280 & 175 & 44 & 61 & 176 & 0.693 \\
DC & 151 & 237 & 142 & 36 & 59 & 145 & 1.840 \\
BM & 151 & 403 & 154 & 39 & 210 & 145 & 1.328 \\
\bottomrule
\end{tabular}
\end{center}
\end{table}

\subsection{Models and Training Configuration} \label{apdx:models}

Table~\ref{tab:models} records each model's original mechanism, implementation source, and initial method-specific configuration. The common interfaces use shared traffic targets and model-specific inputs derived from the available regional context. Table~\ref{tab:config} records the initial optimization and run metadata.

\begin{table}[!ht]
\caption{Method-specific configurations and documented comparison controls.}
\label{tab:models}
\centering\scriptsize
\setlength{\tabcolsep}{3pt}
\renewcommand{\arraystretch}{1.18}
\begin{tabularx}{\textwidth}{@{}ll>{\raggedright\arraybackslash}Xcccc>{\raggedright\arraybackslash}p{1.45cm}@{}}
\toprule
Model & Track & Original model mechanism & Src & Width & Depth & \shortstack{Diffusion\\train/sample} & Checkpoint \\
\midrule
KG-Diff & Generation & Knowledge-graph conditioned diffusion & PF & 128 & 4 & 300/300 & Best validation \\
MCDiff & Generation & Multimodal conditional diffusion & PF & 128 & 4 & 300/30 & Best validation \\
MobiGPT & Generation & Prompted diffusion Transformer & PF & 64 & 2 & 80/80 & Best validation \\
STK-Diff & Generation & Temporal and graph knowledge & PF & 64 & 2 & 80/40 & Best validation \\
ZoomDiff & Generation & Multiscale refinement & PF & 64 & 2 & 80/staged & Best validation \\
5GT-GAN & Generation & Recurrent GAN & AR & 64 & 1 & \shortstack{Non-\\diffusion} & Final snapshot \\
SeasonalMean & Generation & Mean weekly profile & BN & \multicolumn{2}{c}{No backbone} & \shortstack{Direct\\rule} & Deterministic \\
GeoKNN & Generation & Inverse-distance spatial transfer & BN & \multicolumn{2}{c}{No backbone} & \shortstack{Direct\\rule} & Deterministic \\
\midrule
MobiFM & Forecasting & Memory and expert diffusion Transformer & AR & 64 & 2 & 80/80 & Best validation \\
DiffSTG & Forecasting & Graph diffusion & AR & 64 & 4 & 80/40 & Best validation \\
PatchTST & Forecasting & Patched temporal Transformer & AR & 64 & 2 & \shortstack{Non-\\diffusion} & Best validation MSE \\
LastDay & Forecasting & Previous-day repetition & BN & \multicolumn{2}{c}{No backbone} & \shortstack{Direct\\rule} & Deterministic \\
\bottomrule
\end{tabularx}
\par\medskip
\begin{tabularx}{\textwidth}{@{}p{0.23\textwidth}>{\raggedright\arraybackslash}X@{}}
\toprule
\textbf{Comparison control} & \textbf{Recorded rule} \\
\midrule
Regional partitions & Shared training, validation, and test regions within each city and track \\
Evaluation units & Generation uses 168-hour windows. Forecasting uses 84-hour histories and 84-hour targets \\
Normalization & Parameters are fitted on training regions and training windows \\
Checkpoint selection & Recorded validation minimum for diffusion and Transformer models. The GAN uses its final snapshot \\
Output comparison & Indexed targets and outputs are evaluated in physical units under the same metrics and task rules within each track \\
\bottomrule
\end{tabularx}
\par\smallskip
\begin{minipage}{\textwidth}\footnotesize
AR denotes an author-code adaptation, PF a paper-based implementation, and BN a benchmark-native baseline, following the implementation inventory. Depth counts the configured blocks or layers of the corresponding backbone. The deterministic controls do not train a neural backbone. Non-diffusion and direct-rule entries identify methods without a diffusion schedule. The recurrent GAN uses one bidirectional recurrent layer in each generator and discriminator. ZoomDiff uses three refinement stages, with 80 schedule positions and 77 denoiser calls in the recorded sampler. PatchTST uses patch length 16, stride 8, four attention heads, feed-forward width 256, dropout 0.1, and reversible instance normalization. The learned models use batch size 128. AdamW uses learning rate $10^{-3}$ and weight decay $10^{-4}$. The GAN retains Adam with learning rates $5\times10^{-4}$ for generation and reconstruction and $4\times10^{-4}$ for discrimination. Run metadata are given in Table~\ref{tab:config}.
\end{minipage}
\end{table}

\begin{table}[!ht]
\caption{Run metadata and optimization settings.}
\label{tab:config}
\centering\small
\begin{tabularx}{\textwidth}{@{}l>{\raggedright\arraybackslash}X@{}}
\toprule
Setting & Value \\
\midrule
Batch size & 128 \\
Hidden width & 64, with width 128 for KG-Diff and MCDiff \\
Backbone depth & Method-specific values in Table~\ref{tab:models} \\
Diffusion steps & Method-specific training and sampling schedules in Table~\ref{tab:models} \\
Training epochs & 160 \\
Optimizer & AdamW with weight decay $10^{-4}$, with native Adam updates for the GAN \\
Learning rate & $10^{-3}$ for AdamW, with GAN rates reported in Table~\ref{tab:models} \\
Checkpoint rule & Recorded validation minimum, with the GAN using its final snapshot \\
Normalization fit & Training regions and training windows \\
Evaluation scale & Physical units after the recorded inverse transformation \\
Hardware & $4\times$ NVIDIA RTX 5090 \\
\bottomrule
\end{tabularx}
\end{table}

\paragraph{Method-specific adaptation.}
KG-Diff maps the available regional context to its knowledge-conditioned frequency denoiser and uses the shared 168-hour traffic target. MCDiff retains its multimodal diffusion interface with tabular regional context, regional POI distribution information, and a zero image input, while evaluation uses the demand channel. MobiGPT uses its base-station generation interface with projected environmental context and weekly outputs. STK-Diff receives regional attributes and coordinates through the available-context spatial encoder, with a zero image placeholder.
For ZoomDiff, we adapt its grid-based representation to regional traffic by replacing the initial uniform region-to-grid allocation with an area-weighted mapping that preserves regional traffic totals. Generated grid values are aggregated back to the benchmark regions for evaluation in the original traffic units. The revised ZoomDiff results use this mapping.
The recurrent GAN uses its synthesis branch with reconstruction and adversarial updates on single-channel weekly windows. For forecasting, MobiFM uses the common context and calendar interface, DiffSTG uses the per-region sequence wrapper, and PatchTST retains temporal patches and reversible normalization, all with 84-hour histories and 84-hour horizons. SeasonalMean broadcasts a training-derived mean weekly profile, GeoKNN transfers training-region profiles using inverse-distance weights, and LastDay repeats the final observed day over the forecast horizon.

\paragraph{Optimization evidence and physical-unit evaluation.}
Table~\ref{tab:models} records shared comparison controls alongside the initial method-specific capacity, sampling, and checkpoint rules. The archived histories show validation-objective reductions of $87.22\%$ to $91.59\%$ for MobiGPT and $45.27\%$ to $55.12\%$ for the updated ZoomDiff across the three cities. For MobiGPT, the final validation objective remains within $0.52\%$ of the selected minimum in every city. These results document substantial optimization progress and stable late-stage validation behavior for MobiGPT. Table~\ref{tab:generator_optimization_history} summarizes representative validation histories. A separate archive check aligns observed targets through their region and window indices and reproduces them exactly after the recorded float32 normalization and inverse transformation. This verifies the indexed target alignment and target transformation used for evaluation. LBE quantifies total-volume discrepancy in the stored model outputs, and the remaining diagnostics characterize their spatial and temporal properties.
All numerical comparisons use the adaptations documented above.

\begin{table}[!ht]
\caption{Representative validation-objective reductions for learned generation methods.}
\label{tab:generator_optimization_history}
\centering\small
\begin{tabular}{@{}lrrr@{}}
\toprule
Model & NYC reduction (\%) & DC reduction (\%) & BM reduction (\%) \\
\midrule
KG-Diff & 41.87 & 39.97 & 83.22 \\
MobiGPT & 87.22 & 91.59 & 91.46 \\
STK-Diff & 47.50 & 79.17 & 88.75 \\
ZoomDiff & 55.12 & 45.27 & 47.26 \\
\bottomrule
\end{tabular}
\par\smallskip
\begin{minipage}{\textwidth}\footnotesize
Reduction is $100(L_{\mathrm{first}}-L_{\mathrm{min}})/L_{\mathrm{first}}$, where $L_{\mathrm{first}}$ is the first recorded validation objective and $L_{\mathrm{min}}$ its recorded minimum. Each method retains its own objective and objective scale. The table reports representative optimization trajectories, while Table~\ref{tab:models} specifies the checkpoint rule for every evaluated method.
\end{minipage}
\end{table}

\subsection{Detailed Experimental Setup} \label{apdx:setup}

\paragraph{Datasets.} We evaluate on three U.S. cities: New York City (NYC), Washington, D.C. (DC), and Baltimore (BM). Each city provides hourly regional mobile traffic together with the regional spatial context defined in Section~\ref{sec:pre}. Regions are partitioned spatially into disjoint training, validation, and test sets; only training regions are used for model fitting, and test regions remain entirely unseen during training. The three cities contain 61, 59, and 210 test regions, respectively.
For generation, each sample is a 168-hour weekly window, with windows shifted by one day and treated as exchangeable; generated windows are therefore not paired one-to-one with observed windows. For forecasting, each sample consists of an 84-hour future window paired with its corresponding history. Dataset sizes, split statistics, coefficients of variation of observed regional mean traffic, and city-specific blindness references are reported in Table~\ref{tab:data}. Both the coefficients of variation and the reference values vary substantially across cities, with the latter differing by a factor of 4.9; we therefore normalize both SDR and $\mathrm{SAD}^{\star}$ within each city.

\paragraph{Models.} We evaluate eight generation models and four forecasting models, covering the four methodological families introduced in Section~\ref{sec:intro}.
The generation models include two transparent baselines, SeasonalMean, which averages traffic by hour-of-week, and GeoKNN~\citep{kanevski2008machine}, which transfers traffic from training regions using inverse-distance weighting; one recurrent GAN, 5GT-GAN~\citep{pandey20235gt}; four diffusion models incorporating spatial knowledge or multi-scale structure, KG-Diff~\citep{chai2024kgdiff}, MCDiff~\citep{chai2026mcdiff}, STK-Diff~\citep{chai2025stkdiff}, and ZoomDiff~\citep{qi2025zoomdiff}; and the diffusion-Transformer foundation model MobiGPT~\citep{qi2025mobigpt}. The forecasting models include the LastDay baseline~\citep{zhu2017deep}, which repeats the previous day, the graph diffusion model DiffSTG~\citep{wen2023diffstg}, the patch-based temporal Transformer PatchTST~\citep{nie2023patchtst}, and the foundation model MobiFM~\citep{chai2026mobifm}. We annotate each implementation by source: AR denotes adaptations of author-released code, PF denotes paper-based reproductions, and BN denotes benchmark-native baselines. Five of the six learned generation models use paper-based implementations. Appendix~\ref{apdx:models} documents the evaluated interfaces, method-specific adaptations, and optimization evidence. During auditing, we identified one model that copied target-region traffic into a conditioning channel; all results from this model are excluded.

\paragraph{Evaluation protocol.} Tables~\ref{tab:models} and~\ref{tab:config} record the initial model capacity, sampling schedules, and checkpoint rules. Normalization parameters are fitted only on training regions and training windows, and all outputs are transformed back to the physical scale before any metric is computed; the normalization-fit rule is recorded in Table~\ref{tab:config}. All metrics are computed directly from saved model outputs, including the updated ZoomDiff runs.
For generation, SDR, $\mathrm{SAD}^{\star}$, and the four mean-field PENTAD metrics compare the generated and observed cross-window mean fields. DLD instead compares the empirical distributions of values normalized by their respective cell means across windows within each jointly active region–hour cell. These comparisons are invariant to window ordering.
Forecasting metrics are instead computed on paired future windows.
Generation and forecasting are reported separately because profile errors and paired forecast errors use different comparison objects: generation profile errors range from 26.8 to 8932.4, whereas paired forecasting errors range only from 12.8 to 86.4, making pooled comparisons misleading. For the five downstream tasks, test windows are partitioned into non-overlapping decision and evaluation blocks: the former are used to select actions, and the latter to compute costs. Reference operating points are listed in Table~\ref{tab:tasks}, with the evaluated operating ranges in Appendices~\ref{apdx:g4_extended} and~\ref{apdx:operating_sensitivity}. To examine whether existing evaluation practices capture losses of spatial heterogeneity, we additionally compute eight metrics commonly used in prior mobile traffic studies: four fit-oriented metrics, MAE, RMSE, sMAPE, and peak error; and four deployment-oriented metrics: congestion miss cost, capacity-planning regret, hotspot migration distance, and volatility error. The capacity-planning regret follows the definition used in prior work and differs from the G1 task in Section~\ref{sec:utility_evaluation} in both its loss function and reference policy; the two should therefore not be used interchangeably. Full metric definitions are provided in Appendix~\ref{apdx:metrics}.

\subsection{Details of the PENTAD Perspectives} \label{apdx:pentad}
This section gives the full definitions of the perspectives summarized in Section~\ref{sec:quality_evaluation}.

\paragraph{Level Bias Error~(LBE).}
We measure the relative difference in overall traffic volume using
\begin{equation}
    \mathrm{LBE} = \frac{|\widehat{T}-T|}{T}.
    \label{eq:lbe}
\end{equation}
This score captures over- or underestimation of total demand, independently of how that demand is distributed across regions and time. We also retain the signed counterpart $(\widehat{T}-T)/T$ to distinguish the two directions of error, which can have different operational consequences.

\paragraph{Temporal Profile Divergence~(TPD).}
We compare the observed and modeled temporal shares using Jensen--Shannon divergence~\citep{lin1991divergence}:
\begin{equation}
\begin{aligned}
    \mathrm{TPD} &= \frac{1}{2}\mathrm{KL}_2(p\|m) + \frac{1}{2}\mathrm{KL}_2(\widehat{p}\|m), \\
    m &= \frac{p+\widehat{p}}{2},
\end{aligned}
\label{eq:tpd}
\end{equation}
where $\mathrm{KL}_2$ denotes Kullback--Leibler divergence with base-2 logarithms. TPD evaluates when citywide demand occurs, independently of total traffic volume. It is also unchanged by spatial reallocations that preserve the citywide temporal profile.

\subsubsection{Coupling Lift Error on nonnegative mean fields}
\label{apdx:cle_nonnegative}

\paragraph{Input and notation.}
Let $X\in\mathbb{R}_{+}^{W\times R\times H}$ denote the observed window tensor and let $\widehat X\in\mathbb{R}_{+}^{\widehat W\times R\times H}$ denote the modeled tensor. The coupling score compares their mean fields
\begin{equation}
 M_{rt}=\frac{1}{W}\sum_{w=1}^{W}X_{wrt},
 \qquad
 \widehat M_{rt}=\frac{1}{\widehat W}\sum_{w=1}^{\widehat W}\widehat X_{wrt}.
 \label{eq:cle_mean_fields}
\end{equation}
For a nonzero mean field $M$, write $T(M)=\sum_{r,t}M_{rt}$, $\bar m(M)=T(M)/(RH)$, and $P(M)=M/T(M)$. Let $U_{rt}=1/(RH)$ and define the set of unit-mass matrices with uniform marginals by
\begin{equation}
 \mathcal U_{R,H}
 =\left\{B\in\mathbb{R}_{+}^{R\times H}
 \;\middle|\;
 \sum_{t=1}^{H}B_{rt}=\frac1R,
 \quad
 \sum_{r=1}^{R}B_{rt}=\frac1H
 \right\}.
 \label{eq:cle_uniform_transport_polytope}
\end{equation}
The same region and relative-time coordinates are used for both fields. Window pairing is unnecessary because this metric operates on the two mean fields. In the numerical evaluation, tiny negative values caused by floating-point roundoff are clipped to zero before computing these means.

\paragraph{Positive regularization of nonnegative inputs.}
The reported implementation uses the dimensionless smoothing parameter $\delta=10^{-9}$ and numerical zero threshold $\varepsilon_0=10^{-12}$. Define
\begin{equation}
 Q_\delta(M)=
 \begin{cases}
 \displaystyle\frac{P(M)+\delta U}{1+\delta},
       &\bar m(M)>\varepsilon_0,\\[6pt]
 U,    &\bar m(M)\leq\varepsilon_0.
 \end{cases}
 \label{eq:cle_positive_smoothing}
\end{equation}
Every entry of $Q_\delta(M)$ is strictly positive and its total mass is one. In particular, for an active field its entries satisfy
\begin{equation}
 [Q_\delta(M)]_{rt}\geq\frac{\delta}{RH(1+\delta)}>0.
 \label{eq:cle_smoothing_lower_bound}
\end{equation}
This is exactly the preprocessing used in the evaluation code. Indeed,
\begin{equation}
 \frac{M/\bar m(M)+\delta\mathbf 1_R\mathbf 1_H^\top}
      {\sum_{r,t}\{M_{rt}/\bar m(M)+\delta\}}
 =\frac{M+\delta\bar m(M)\mathbf 1_R\mathbf 1_H^\top}
        {T(M)(1+\delta)}
 =\frac{P(M)+\delta U}{1+\delta}.
 \label{eq:cle_code_equivalence}
\end{equation}
Thus the implementation adds a mean-relative positive pseudocount to \emph{every} cell.
A mean-relative positive pseudocount is added to every cell.
The fraction of total mass assigned to the uniform component before balancing is $\delta/(1+\delta)$, independently of the traffic unit or total demand.

If an entire field is zero, its interaction structure is not identified by any traffic mass. Equation~\eqref{eq:cle_positive_smoothing} assigns it the uniform representative by a stated convention. This yields a finite coupling score, while the total-volume discrepancy is evaluated separately by LBE. Zero rows and zero columns in an otherwise active field are retained and handled through the same smoothing rule.

\paragraph{Canonicalization and the complete score.}
For a strictly positive matrix $Q$ of unit mass, define its canonical representative as the KL projection
\begin{equation}
 S(Q)
 =\mathop{\arg\min}_{B\in\mathcal U_{R,H}}
 D_{\mathrm{KL}}(B\Vert Q),
 \qquad
 D_{\mathrm{KL}}(B\Vert Q)
 =\sum_{r,t}B_{rt}\log\frac{B_{rt}}{Q_{rt}},
 \label{eq:cle_kl_projection}
\end{equation}
where $0\log0=0$. Define $C_\delta(M)=S(Q_\delta(M))$. The score used in the experiments is
\begin{equation}
 \boxed{\displaystyle
 \mathrm{CLE}_\delta(\widehat X,X)
 =\frac12\sum_{r=1}^{R}\sum_{t=1}^{H}
 \left|[C_\delta(\widehat M)]_{rt}
              -[C_\delta(M)]_{rt}\right|.}
 \label{eq:cle_complete_definition}
\end{equation}
The paper abbreviates $\mathrm{CLE}_{10^{-9}}$ as CLE. Equations~\eqref{eq:cle_mean_fields}--\eqref{eq:cle_complete_definition} define the score for every finite nonnegative input tensor, including tensors with zero mean-field entries.

\paragraph{Existence and uniqueness.}
The feasible set $\mathcal U_{R,H}$ is nonempty and compact because it contains $U$. For positive $Q$, the objective in Equation~\eqref{eq:cle_kl_projection} is continuous on this set and strictly convex, so it has a unique minimizer. The minimizer is positive. If a feasible minimizer had a zero entry, mixing it with $U$ by a sufficiently small positive amount would have a negative infinite first-order contribution from the newly positive entries of $b\log b$, contradicting optimality. The first-order conditions of the constrained problem therefore give
\begin{equation}
 \log\frac{B_{rt}}{Q_{rt}}+1+\alpha_r+\beta_t=0,
 \qquad
 B_{rt}=u_r Q_{rt}v_t,
 \label{eq:cle_kkt_form}
\end{equation}
for positive scaling factors $u_r$ and $v_t$. Hence
\begin{equation}
 S(Q)=\operatorname{diag}(u)Q\operatorname{diag}(v),
 \label{eq:cle_positive_sinkhorn_form}
\end{equation}
with the prescribed uniform row and column sums. The canonical matrix is unique, although $u$ and $v$ are determined only up to the reciprocal transformation $(u,v)\mapsto(cu,v/c)$. This is the matrix-scaling construction underlying Sinkhorn normalization~\citep{sinkhorn1967,cuturi2013sinkhorn}.

\paragraph{Range and regional weighting.}
Both canonical matrices in Equation~\eqref{eq:cle_complete_definition} are probability matrices. Consequently,
\begin{equation}
 0\leq\mathrm{CLE}_\delta
 \leq\frac12\sum_{r,t}\{[C_\delta(\widehat M)]_{rt}
                         +[C_\delta(M)]_{rt}\}=1.
 \label{eq:cle_range}
\end{equation}
Their marginals assign mass $1/R$ to every region and $1/H$ to every relative hour. For example, the contribution of any one region to CLE is at most
\begin{equation}
 \frac12\sum_t
 \left|[C_\delta(\widehat M)]_{rt}-[C_\delta(M)]_{rt}\right|
 \leq\frac1R.
 \label{eq:cle_region_bound}
\end{equation}
Analogously, a single time column contributes at most $1/H$. This makes the aggregation an interaction comparison after marginal equalization, rather than a traffic-volume-weighted discrepancy dominated by the busiest regions.

\paragraph{Scale invariance and marginal invariance.}
For any $c>0$ such that $\bar m(M)$ and $c\bar m(M)$ remain in the active-field branch, $P(cM)=P(M)$, and hence
\begin{equation}
 C_\delta(cM)=C_\delta(M).
 \label{eq:cle_regularized_global_invariance}
\end{equation}
Independent positive rescaling of either field leaves CLE unchanged if that field stays in the same numerical branch.
Equation~\eqref{eq:cle_positive_smoothing} defines the zero-field convention.

For the ideal positive-input operator without smoothing, the exact row and column invariance is
\begin{equation}
 S\!\left(\operatorname{diag}(a)P\operatorname{diag}(b)\right)
 =S(P),\qquad a_r>0,\ b_t>0.
 \label{eq:cle_ideal_marginal_invariance}
\end{equation}
A global normalization of the matrix inside $S$ is immaterial. To see the identity, substitute $P'=\operatorname{diag}(a)P\operatorname{diag}(b)$ into the KL objective. On $\mathcal U_{R,H}$, the additional terms are
\begin{equation}
 -\sum_{r,t}B_{rt}\log a_r-\sum_{r,t}B_{rt}\log b_t
 =-\frac1R\sum_r\log a_r-\frac1H\sum_t\log b_t,
 \label{eq:cle_invariance_proof}
\end{equation}
which do not depend on $B$, so the unique minimizer is unchanged. In particular, $S(qp^\top)=U$ for positive probability vectors $q$ and $p$. The unsmoothed operator therefore removes positive separable marginal scaling.

The finite-$\delta$ extension applies this operator to $Q_\delta(M)$. Adding a uniform component and multiplying the original field by nonuniform row and column factors do not generally commute. Exact Equation~\eqref{eq:cle_ideal_marginal_invariance} is therefore a property of the positive unsmoothed operator, while the implemented extension has exact global-scale invariance within each numerical branch  and a regularization-dependent approximation to marginal invariance on positive fields. For a fixed strictly positive field, $C_\delta(M)\to S(P(M))$ as $\delta\downarrow0$ by continuity and uniqueness of the KL projection. At zero-support boundaries, Equations~\eqref{eq:cle_positive_smoothing} and \eqref{eq:cle_complete_definition} specify the chosen extension directly. We assess its numerical influence using the sensitivity check below.

\paragraph{Numerical implementation.}
Starting from $A^{(0)}=Q_\delta(M)$, iterative proportional fitting alternates
\begin{equation}
 A^{(k+1/2)}_{rt}
 =A^{(k)}_{rt}\frac{1/R}{\sum_s A^{(k)}_{rs}},
 \qquad
 A^{(k+1)}_{rt}
 =A^{(k+1/2)}_{rt}\frac{1/H}{\sum_q A^{(k+1/2)}_{qt}}.
 \label{eq:cle_ipf_iterations}
\end{equation}
The implementation uses float64 arithmetic, lower-bounds denominator sums by $10^{-12}$ for numerical protection, and stops after a complete row-column update when the maximum row-marginal residual is below $10^{-12}$. Column marginals are normalized in the final half-step. The iteration cap is $10^4$, and the returned matrix is normalized to unit total mass. The relevant convergence diagnostic is
\begin{equation}
 \rho(A)=\max\left\{
 \max_r\left|\sum_t A_{rt}-\frac1R\right|,
 \max_t\left|\sum_r A_{rt}-\frac1H\right|
 \right\}.
 \label{eq:cle_numerical_residual}
\end{equation}
The exact metric is defined by the KL projection, and a computed score is its numerical approximation. An iteration limit alone is not a convergence certificate, so residuals should accompany any case that reaches the cap.

\paragraph{Application and reproducibility check.}
The complete definition reproduces all 36 model-city CLE scores in the main experiment archive with maximum absolute discrepancy $8.33\times10^{-17}$. All 72 observed and modeled canonical fields reach the stated tolerance within 61 iterations, with maximum residual $9.684\times10^{-13}$. The observed mean fields contain no zero cells. The evaluated modeled mean fields include seven zero cells for KG-Diff in BM, 3,886 for MobiFM in BM, and ten for PatchTST in BM, showing that the regularized definition is already exercised by the reported evaluation.

We additionally evaluate every main model-city comparison at
\begin{equation}
 \delta\in\{10^{-12},10^{-10},10^{-9},10^{-8},10^{-6}\}.
 \label{eq:cle_delta_sweep}
\end{equation}
Every city's model ordering is unchanged throughout this six-order-of-magnitude range, with Spearman correlation one relative to the default. The largest absolute CLE change is $3.963\times10^{-5}$ over $10^{-12}\leq\delta\leq10^{-8}$ and $4.096\times10^{-3}$ over the complete tested range. Full per-model and per-city scores, convergence residuals, and tests containing zero rows, zero columns, and all-zero fields are provided with the evaluation code.

\begin{table}[!ht]
\caption{CLE regularization sensitivity over the 36 model-city comparisons.}
\label{tab:cle_regularization_sensitivity}
\centering\small
\begin{tabular}{@{}rrrrr@{}}
\toprule
$\delta$ & Max. score change & Max. residual & Max. iterations & Min. rank $\rho$ \\
\midrule
$10^{-12}$ & $4.40\times10^{-6}$ & $9.68\times10^{-13}$ & 61 & 1.000 \\
$10^{-10}$ & $3.97\times10^{-6}$ & $9.68\times10^{-13}$ & 61 & 1.000 \\
$10^{-9}$ & $0$ & $9.68\times10^{-13}$ & 61 & 1.000 \\
$10^{-8}$ & $3.96\times10^{-5}$ & $9.68\times10^{-13}$ & 61 & 1.000 \\
$10^{-6}$ & $4.10\times10^{-3}$ & $9.68\times10^{-13}$ & 57 & 1.000 \\
\bottomrule
\end{tabular}
\par\smallskip
\begin{minipage}{\textwidth}\footnotesize
Score changes are absolute deviations from $\delta=10^{-9}$. Residual and iteration maxima cover all 72 observed and modeled fields. The last column is the minimum within-city Spearman correlation with the default ranking across the three cities. All tested canonicalizations reach the stated tolerance.
\end{minipage}
\end{table}

\subsubsection{Explicit definition and properties of Dispersion Law Distance}
\label{apdx:dld_explicit}

\paragraph{Cellwise relative fluctuations.}
Let $X\in\mathbb{R}_{+}^{W\times R\times H}$ and
$\widehat X\in\mathbb{R}_{+}^{\widehat W\times R\times H}$ denote observed
and modeled windows on the same region and relative-time axes. Here $w$
indexes windows, $r$ indexes regions, and $t$ is the relative position within
a window. Generation uses $H=168$, and forecasting uses only the $H=84$
future positions. Define the two cross-window means separately,
\begin{equation}
 \mu_{rt}=\frac{1}{W}\sum_{w=1}^{W}X_{wrt},
 \qquad
 \widehat\mu_{rt}=\frac{1}{\widehat W}
       \sum_{w=1}^{\widehat W}\widehat X_{wrt}.
 \label{eq:dld_cell_means}
\end{equation}
The evaluation implementation first maps each input entry to its nonnegative
part, which also removes negligible negative roundoff in archived targets.
For a cell with positive mean, its dimensionless centered fluctuation is
\begin{equation}
 U_{wrt}=\frac{X_{wrt}-\mu_{rt}}{\mu_{rt}},
 \qquad
 \widehat U_{wrt}=
       \frac{\widehat X_{wrt}-\widehat\mu_{rt}}{\widehat\mu_{rt}}.
 \label{eq:dld_fluctuations}
\end{equation}
Thus the observed and modeled fluctuations use their \emph{respective}
cell means. Both empirical fluctuation distributions have mean zero.
Equivalently, one may use the nonnegative ratios
$Z_{wrt}=X_{wrt}/\mu_{rt}=U_{wrt}+1$ and
$\widehat Z_{wrt}=\widehat X_{wrt}/\widehat\mu_{rt}=\widehat U_{wrt}+1$.
The implementation uses these ratios, and their Wasserstein distance is
identical to that of the centered fluctuations by common-translation
invariance.

\paragraph{Empirical laws and cellwise distance.}
Write $\delta_z$ for a unit point mass at $z$. For each included cell, define
\begin{equation}
 \nu_{rt}=\frac{1}{W}\sum_{w=1}^{W}\delta_{U_{wrt}},
 \qquad
 \widehat\nu_{rt}=\frac{1}{\widehat W}
                    \sum_{w=1}^{\widehat W}\delta_{\widehat U_{wrt}}.
 \label{eq:dld_empirical_laws}
\end{equation}
Let $F_{rt}$ and $\widehat F_{rt}$ denote their empirical distribution
functions, with generalized inverses $F^{-1}(u)=\inf\{z:F(z)\geq u\}$.
The cellwise discrepancy is the one-dimensional Wasserstein distance
\begin{align}
 d_{rt}
 &= W_1(\nu_{rt},\widehat\nu_{rt})
 =\inf_{\pi\in\Pi(\nu_{rt},\widehat\nu_{rt})}
       \int_{\mathbb R^2}|u-v|\,\mathrm d\pi(u,v) \notag\\
 &=\int_0^1\left|F^{-1}_{rt}(a)-\widehat F^{-1}_{rt}(a)\right|\,\mathrm da
 =\int_{\mathbb R}\left|F_{rt}(z)-\widehat F_{rt}(z)\right|\,\mathrm dz.
 \label{eq:dld_wasserstein}
\end{align}
The one-dimensional distribution-function characterization is classical
\citep{vallender1974wasserstein}. When $W=\widehat W$, as in all reported
experiments, let $U_{(i)rt}$ and $\widehat U_{(i)rt}$ be independently sorted
order statistics. Then
\begin{equation}
 d_{rt}=\frac{1}{W}\sum_{i=1}^{W}
                  \left|U_{(i)rt}-\widehat U_{(i)rt}\right|
       =\frac{1}{W}\sum_{i=1}^{W}
                  \left|Z_{(i)rt}-\widehat Z_{(i)rt}\right|.
 \label{eq:dld_sorted}
\end{equation}
This is an exact empirical Wasserstein calculation. For unequal sample
counts, Equation~\eqref{eq:dld_wasserstein} remains the definition and is
evaluated with the empirical masses $1/W$ and $1/\widehat W$.
Independent sorting compares the two empirical laws for exchangeable windows.
Forecasting DLD applies the same marginal comparison
to the future-window tensors, while paired forecast errors are reported
separately.

\paragraph{Zero means and the aggregation domain.}
For nonnegative samples, a zero cell mean implies that every sample at
that cell is zero, so a relative fluctuation normalized by that mean is
undefined. The reported implementation uses the joint-active set
\begin{equation}
 \mathcal A_\varepsilon(X,\widehat X)
 =\left\{(r,t):\mu_{rt}>\varepsilon
                  \ \text{and}\ \widehat\mu_{rt}>\varepsilon\right\},
 \qquad \varepsilon=10^{-12},
 \label{eq:dld_active_set}
\end{equation}
with $\varepsilon$ expressed in the units of the evaluated field. It is an
eligibility threshold and each denominator is the corresponding unmodified cell mean. The complete
scalar definition is
\begin{equation}
 \boxed{\displaystyle
 \operatorname{DLD}(\widehat X,X)
 =\frac{1}{|\mathcal A_\varepsilon|}
     \sum_{(r,t)\in\mathcal A_\varepsilon}
       W_1(\widehat\nu_{rt},\nu_{rt})}
 \quad\text{if }|\mathcal A_\varepsilon|>0.
 \label{eq:dld_complete}
\end{equation}
If the joint-active set is empty, the score is undefined and is represented
as NaN in the implementation. To make its evaluation domain explicit, we
report the active-cell coverage and support disagreement,
\begin{equation}
 \gamma=\frac{|\mathcal A_\varepsilon|}{RH},
 \qquad
 \eta=\frac{1}{RH}\sum_{r,t}
    \left|\mathbf 1\{\mu_{rt}>\varepsilon\}
          -\mathbf 1\{\widehat\mu_{rt}>\varepsilon\}\right|.
 \label{eq:dld_coverage}
\end{equation}
These quantities expose excluded cells and are reported alongside the
existing DLD score. DLD measures relative fluctuation laws on this explicit
domain. Level, mean-allocation, and support discrepancies are interpreted
using the corresponding mean-field metrics and the coverage report.

\paragraph{Small positive means and threshold sensitivity.}
A cell with $0<\min(\mu_{rt},\widehat\mu_{rt})\leq\varepsilon$ is
excluded from the DLD average and lowers the reported coverage $\gamma$.
If both means exceed $\varepsilon$, the cell is included and each series
is divided by its own mean, even when absolute demand is low. For
nonnegative samples, $0\leq X_{wrt}/\mu_{rt}\leq W$ for a positive
observed mean, with the analogous bound $\widehat W$ for the modeled ratios.

\begin{figure}[!htbp]
\centering
\includegraphics[width=0.96\linewidth]{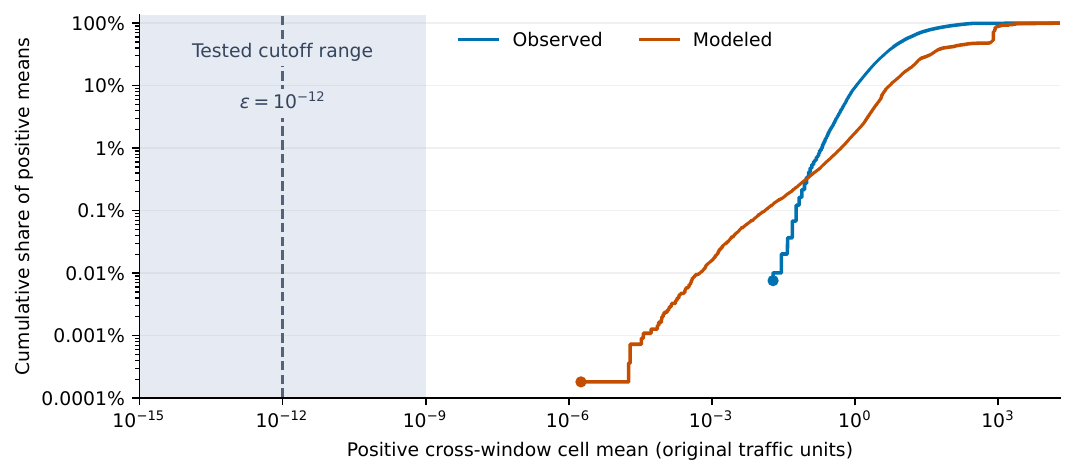}
\caption{Empirical cumulative distributions of positive cross-window
cell means used by DLD. Each run contributes its region--time cells, so the
same observed cell may appear in multiple model runs. The shaded interval
shows the tested cutoff range, and the dashed line marks the default cutoff.
Each curve is normalized by its number of positive entries.}
\label{fig:dld_positive_cell_means}
\end{figure}

Figure~\ref{fig:dld_positive_cell_means} shows the distributions
across all 36 archived model--city runs. The smallest positive observed
and modeled means are $1.92\times10^{-2}$ and $1.80\times10^{-6}$,
respectively. The 3,903 modeled means excluded at the default cutoff of
$10^{-12}$ are all exactly zero. Every positive mean exceeds the upper
end of the tested cutoff range $[10^{-15},10^{-9}]$, so the set of
eligible cells is identical throughout that range.

\paragraph{Contribution of low-mean cells.}
Across the 36 original archived model--city evaluations, we ranked active cells by the smaller of the observed and modeled means, $\min(\mu_{rt},\widehat{\mu}_{rt})$, including ties at each cutoff. We measured each lower tail's contribution as its share of the summed cellwise Wasserstein distances and recomputed DLD after excluding those cells. The lowest $1\%$ contributed a median of $3.30\%$ of DLD and at most $5.84\%$; excluding them preserved the complete model ordering in all six city--task groups. The lowest $5\%$ contributed a median of $13.17\%$ and at most $19.43\%$; excluding them preserved the complete ordering in four of the six groups and the top model in all six. Low-demand cells can influence individual comparisons, but they did not dominate the score or determine the top model in these checks.

\paragraph{Weighting of regions and time positions.}
Every included region--time cell receives weight
$1/|\mathcal A_\varepsilon|$, independently of its demand magnitude.
Writing $\mathcal A_r=\{t:(r,t)\in\mathcal A_\varepsilon\}$ and
$n_r=|\mathcal A_r|$, Equation~\eqref{eq:dld_complete} can be expressed as
\begin{equation}
 \operatorname{DLD}
 =\sum_{r:n_r>0}\frac{n_r}{|\mathcal A_\varepsilon|}
       \left(\frac{1}{n_r}\sum_{t\in\mathcal A_r}d_{rt}\right).
 \label{eq:dld_region_weights}
\end{equation}
Thus each region has total weight $1/R$ when all $RH$ cells are active.
When zero-mean cells are excluded, a region's weight is proportional to its
number of included time positions. Each active cell has equal weight, and each region contributes in proportion to its number of active cells. City-level scores are computed
separately, and the main model comparison reports their arithmetic mean.

\paragraph{Invariance to mean-field scaling.}
Consider arbitrary positive constants $a_{rt}$ and $b_{rt}$, constant across
windows, and set
$X'_{wrt}=a_{rt}X_{wrt}$ and
$\widehat X'_{wrt}=b_{rt}\widehat X_{wrt}$. Their means are
$\mu'_{rt}=a_{rt}\mu_{rt}$ and
$\widehat\mu'_{rt}=b_{rt}\widehat\mu_{rt}$, giving
\begin{equation}
 U'_{wrt}
 =\frac{a_{rt}X_{wrt}-a_{rt}\mu_{rt}}{a_{rt}\mu_{rt}}
 =U_{wrt},
 \qquad
 \widehat U'_{wrt}=\widehat U_{wrt}.
 \label{eq:dld_scale_proof}
\end{equation}
Consequently,
\begin{equation}
 \operatorname{DLD}(\widehat X',X')
 =\operatorname{DLD}(\widehat X,X)
 \label{eq:dld_scale_invariance}
\end{equation}
whenever the joint-active set is unchanged. The ideal positive-mean
definition uses $\varepsilon=0$, for which positive cellwise rescaling
preserves the active set automatically. With the numerical threshold,
the same conclusion applies whenever the rescaled means remain on their
original side of the eligibility threshold. This scope is stronger than
invariance to a single citywide gain, since each cell may have its own
positive factor.

Using the observed mean for both denominators would have a different
effect. If $\widehat X=cX$, normalizing the modeled centered fluctuation
by $\mu_{rt}$ gives $\widetilde U=cU$. Its cellwise distance is then
\begin{equation}
 W_1(\mathcal L(U),\mathcal L(cU))
 =|c-1|\,\mathbb E|U|,
 \label{eq:dld_observed_denominator_counterexample}
\end{equation}
which mixes a level multiplier into a fluctuation-shape comparison.
Respective-mean normalization in Equation~\eqref{eq:dld_fluctuations}
removes this dependence. In particular, $\widehat X=cX$ gives DLD zero on
the preserved active set, while LBE records the overall level discrepancy.

\paragraph{Interpretation and elementary properties.}
The score is dimensionless, symmetric on its stated evaluation domain,
and invariant to permutations of windows in either field. Let
$\nu^Z_{rt}$ and $\widehat\nu^Z_{rt}$ be the empirical laws of the ratios.
The independent product coupling is feasible in the transport definition.
Because
$Z,\widehat Z\geq0$ and each has empirical mean one,
\begin{equation}
 0\leq d_{rt}
 \leq\mathbb E_{Z\sim\nu^Z_{rt},\,\widehat Z\sim\widehat\nu^Z_{rt}}
              |Z-\widehat Z|
 \leq\mathbb E Z+\mathbb E\widehat Z=2,
 \qquad 0\leq\operatorname{DLD}\leq2.
 \label{eq:dld_bound}
\end{equation}
For an active cell, $d_{rt}=0$ exactly when its two empirical normalized
laws coincide. Thus DLD zero asserts agreement of the included marginal
fluctuation laws, without asserting agreement of the joint dependence
across cells. If a model emits its mean at every window, its relative
fluctuation law is $\delta_0$, and
\begin{equation}
 d_{rt}=W_1(\nu_{rt},\delta_0)
       =\frac{1}{W}\sum_{w=1}^{W}
            \frac{|X_{wrt}-\mu_{rt}|}{\mu_{rt}}.
 \label{eq:dld_deterministic}
\end{equation}
This explains how a model can reproduce the average field yet receive a
positive DLD for suppressing variation across windows. DLD compares the
full one-dimensional empirical laws, rather than only their variances.

\paragraph{Application to the reported benchmark.}
The main archive contains 126 windows per NYC run and 104 per DC or BM
run, with 61, 59, and 210 evaluated regions, respectively. Each city uses
$H=168$ for generation and $H=84$ for forecasting. Recomputing
Equation~\eqref{eq:dld_complete} on all 36 original archived model--city outputs recovers
the archived DLD values with maximum absolute difference
$6.94\times10^{-17}$. The centered-fluctuation form agrees with the ratio
implementation within $2.78\times10^{-17}$. An independent cellwise
Wasserstein calculation on 64 deterministically selected active cells per
run agrees within $1.34\times10^{-15}$. Changing the
eligibility threshold from $10^{-15}$ to $10^{-9}$ changes the scores by at
most $2.78\times10^{-17}$ on this archive.

All observed cell means exceed $\varepsilon$. Joint-active coverage is 100\% for
33 of the 36 runs. Table~\ref{tab:dld_coverage} reports the three remaining
runs. The full model--city coverage and score data accompany the
evaluation outputs.

\begin{table}[ht]
\centering
\caption{DLD active-cell coverage for the three runs with excluded
zero-mean modeled cells.}
\label{tab:dld_coverage}
\small
\begin{tabular}{llrrrr}
\toprule
City & Model & Active cells & Total cells & Coverage (\%) & DLD \\
\midrule
BM & KG-Diff & 35,273 & 35,280 & 99.9802 & 0.347524 \\
BM & MobiFM & 13,754 & 17,640 & 77.9705 & 0.609035 \\
BM & PatchTST & 17,630 & 17,640 & 99.9433 & 0.291561 \\
\bottomrule
\end{tabular}
\end{table}

\paragraph{Minimal reproducible computation.}
After clipping numerical negatives, compute each field's cross-window
means, construct the joint-active mask, divide each included series by its
own mean, sort each series along the window axis, average absolute
differences over sorted windows, and finally average over the active
cells. Return the score together with $\gamma$ and $\eta$. This sequence
fully specifies the normalization, empirical transport calculation,
zero-mean convention, and aggregation used in the reported DLD results.

\subsection{Conventional Metrics} \label{apdx:metrics}

\begin{figure}[htbp]
\centering
\includegraphics[width=\textwidth]{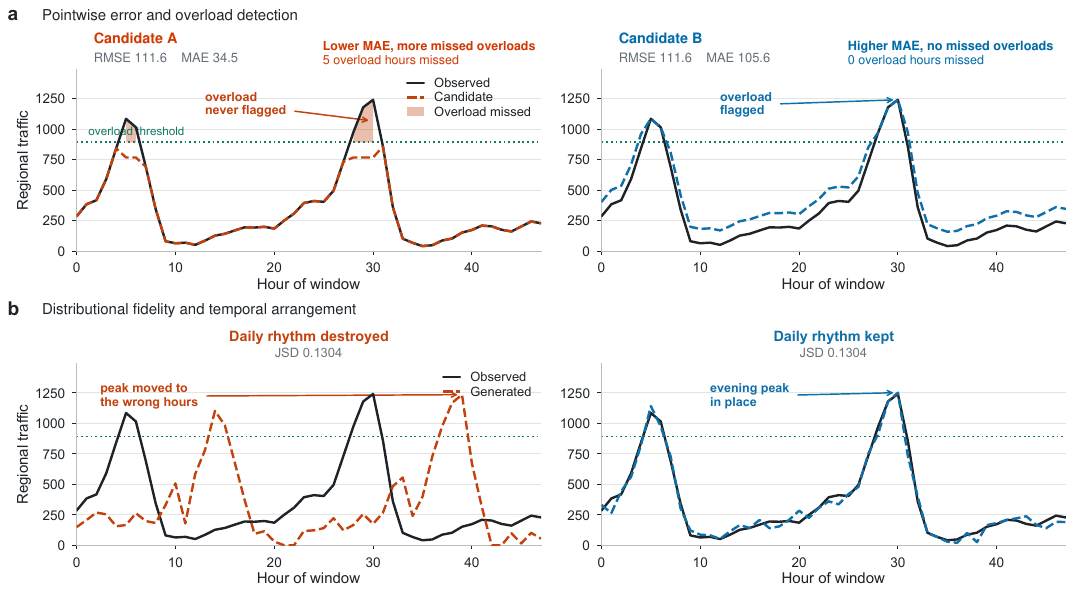}
\caption{Conventional errors and operational properties. In (a), two candidates have equal RMSE, but the lower-MAE candidate misses five overload hours and the other misses none. In (b), equal JSD accompanies different peak timing. The examples motivate direct checks of the operational property of interest. The candidates are constructed from an observed NYC regional profile.}
\label{fig:pitfalls}
\end{figure}

Section~\ref{sec:exp} compares the benchmark scores with eight metrics that prior mobile traffic studies commonly report.  Figure~\ref{fig:pitfalls} illustrates why matching one of these scores does not settle a deployment question. Four of them measure fit: MAE, RMSE, and sMAPE~\citep{hodson2022root,chai2014root} are computed over region--time cells, against the mean profile on the generation track and on paired horizons on the forecasting track, and peak error compares the maximum traffic of each region. Four are deployment-oriented summaries: congestion miss cost, capacity-planning regret, hotspot migration distance, and volatility error.
Table~\ref{tab:metrics} summarizes what each metric measures. Capacity-planning regret here follows its definition in prior work and is distinct from the G1 regret of Section~\ref{sec:utility_evaluation}, which uses the loss and reference policy of Table~\ref{tab:tasks}.

Let $X$ and $\widehat{X}$ denote the observed and modeled fields over the
evaluated region--time cells, and write $(\cdot)_{+}=\max(\cdot,0)$. The four
deployment-oriented metrics are defined as follows.

\begin{description}[leftmargin=1.4em,itemsep=3pt,topsep=3pt]

\item[Congestion miss cost.]
A congestion level $\tau$ is fixed at the $90$th percentile of the observed
field. Each cell contributes its observed exceedance above $\tau$ whenever the
modeled value falls below $\tau$, and the total is normalized by the observed
exceedance mass,
\begin{equation}
  \mathrm{CMC}
  = \frac{\sum_{c}\left(X_c-\tau\right)_{+}\,
          \mathbb{1}\!\left[\widehat{X}_c<\tau\right]}
         {\sum_{c}\left(X_c-\tau\right)_{+}}
  \in [0,1].
  \label{eq:cmc}
\end{equation}
A severe overload that goes undetected therefore costs more than a marginal one,
and the score is comparable across cities of different traffic scale.

\item[Capacity-planning regret.]
Capacity is provisioned per region at the $\alpha=0.95$ quantile of the
predicted demand, $c_r=Q_{\alpha}(\widehat{X}_{\cdot,r,\cdot})$, and charged with
an asymmetric cost whose shortage weight $\lambda_{\mathrm{u}}=19$ and surplus
weight $\lambda_{\mathrm{o}}=1$ satisfy
$\lambda_{\mathrm{u}}/(\lambda_{\mathrm{u}}+\lambda_{\mathrm{o}})=\alpha$, so
that the $\alpha$ quantile minimizes the cost,
\begin{equation}
  C(c)=\operatorname{mean}_{c}\!\left[
      \lambda_{\mathrm{u}}\left(X_c-c\right)_{+}
    + \lambda_{\mathrm{o}}\left(c-X_c\right)_{+}\right].
  \label{eq:cpr_cost}
\end{equation}
Writing $c^{\ast}$ for the same rule applied to observed demand, the reported
score is the relative excess cost,
\begin{equation}
  \mathrm{CPR}
  = \frac{\left(C(c)-C(c^{\ast})\right)_{+}}{C(c^{\ast})}.
  \label{eq:cpr}
\end{equation}

\item[Hotspot migration distance.]
At each window $w$ and hour $t$, the traffic-weighted centroid of the top
$k=\lceil 0.10R\rceil$ regions is computed for both fields,
\begin{equation}
  m(Z)_{w,t}
  = \frac{\sum_{r\in\mathcal{T}_k(Z_{w,\cdot,t})} Z_{w,r,t}\,\mathbf{p}_r}
         {\sum_{r\in\mathcal{T}_k(Z_{w,\cdot,t})} Z_{w,r,t}},
  \label{eq:hotspot_centroid}
\end{equation}
where $\mathcal{T}_k$ returns the top-$k$ region indices and $\mathbf{p}_r$ is
the coordinate pair of region $r$. The metric averages the haversine distance
$d_{\mathrm{hav}}$ between the two centroid trajectories,
\begin{equation}
  \mathrm{HMD}
  = \operatorname{mean}_{w,t}
    d_{\mathrm{hav}}\!\left(m(\widehat{X})_{w,t},\, m(X)_{w,t}\right),
  \label{eq:hmd}
\end{equation}
reported in kilometres. The centroid is recomputed at every hour, so averaging a
whole week before locating one hotspot would not measure migration.

\item[Volatility error.]
Short-term variability is compared through the first difference along time,
$\Delta Z_{\cdot,\cdot,t}=Z_{\cdot,\cdot,t+1}-Z_{\cdot,\cdot,t}$,
\begin{equation}
  \mathrm{VE}
  = \sqrt{\operatorname{mean}\!\left[
      \left(\Delta\widehat{X}-\Delta X\right)^{2}\right]}.
  \label{eq:volatility}
\end{equation}
This charges errors in the rate of change rather than in the level, so a model
that matches the average level but produces an over-smoothed profile is still
penalized.

\end{description}

\begin{table}[ht]
\caption{The eight conventional metrics used for comparison.}
\label{tab:metrics}
\begin{center}
\small
\begin{tabular}{llp{7.6cm}}
\toprule
Metric & Type & What it measures \\
\midrule
MAE & fit & mean absolute error over region--time cells \\
RMSE & fit & root mean squared error over region--time cells \\
sMAPE & fit & symmetric mean absolute percentage error over region--time cells \\
Peak error & fit & relative error of the maximum traffic of each region, averaged over regions \\
Congestion miss cost & deployment & cost of hours in which observed traffic exceeds a congestion threshold but modeled traffic does not \\
Capacity-planning regret & deployment & extra cost when capacity is provisioned from modeled rather than observed peak demand \\
Hotspot migration distance & deployment & distance between the highest-traffic regions under modeled and observed traffic \\
Volatility error & deployment & difference between modeled and observed short-term variability of traffic \\
\bottomrule
\end{tabular}
\end{center}
\end{table}

\subsection{City-Specific References for Spatial Allocation Error} \label{apdx:floors}

For each city, we compute the uniform-allocation reference $\Phi(q)$ of Equation~\ref{eq:blindness_floor} once, by solving the transport problem of Equation~\ref{eq:sad} between uniform regional shares and the observed shares as a linear program with haversine ground distances. To locate this reference on the attainable scale, we also compute the largest transport cost obtained when all traffic share is placed in a single region,
\begin{equation}
    \mathrm{SAD}_{\max}=\max_{r} W_1(\delta_r,q;D),
    \label{eq:sad_max}
\end{equation}
where $\delta_r$ assigns all traffic share to region $r$. Table~\ref{tab:floors} reports both values together with the observed coefficient of variation of regional mean traffic. The reference occupies between 6.6\% (BM) and 24.7\% (DC) of the attainable range, so an output with uniform regional shares already lies in the lowest quarter of the raw error scale in every city. It also varies by a factor of 4.9 across cities, because both the observed shares and the geography differ. These two properties are why Section~\ref{sec:spatial_evaluation} reports $\mathrm{SAD}^{\star}$ relative to the city-specific reference rather than raw SAD.

\begin{table}[ht]
\caption{City-specific reference values for spatial allocation error. $\mathrm{SAD}_{\mathrm{floor}}=\Phi(q)$ is the error of uniform regional shares (Equation~\ref{eq:blindness_floor}) and $\mathrm{SAD}_{\max}$ is the largest attainable error (Equation~\ref{eq:sad_max}). Region counts refer to test regions.}
\label{tab:floors}
\begin{center}
\small
\begin{tabular}{lrrrrr}
\toprule
City & Test regions & Region-mean CV & $\mathrm{SAD}_{\mathrm{floor}}$ (km) & $\mathrm{SAD}_{\max}$ (km) & Floor as \% of range \\
\midrule
NYC & 61 & 0.693 & 0.496 & 2.827 & 17.5\% \\
DC & 59 & 1.840 & 1.931 & 7.825 & 24.7\% \\
BM & 210 & 1.328 & 2.443 & 36.800 & 6.6\% \\
\bottomrule
\end{tabular}
\end{center}
\end{table}

\subsection{Per-City Results of the Generation Track} \label{apdx:percity}

Table~\ref{tab:percity} lists the 24 generation evaluations by city. Region-mean correlation complements SDR by measuring alignment rather than amplitude: in NYC, MCDiff reaches a correlation of 0.412 despite an SDR of 0.041, whereas MobiGPT reaches $-0.027$, so its small remaining variation is not aligned with the observed field. Conversely, GeoKNN in BM retains an SDR of 0.415 but has an $\mathrm{SAD}^{\star}$ of 1.939 and a negative correlation, so matching dispersion alone does not establish accurate allocation. Evaluations with SDR below 0.05 cluster at $\sads\approx 1$, and their CLE lies within 3.7\% of the uniform reference. In DC, the raw SAD of the six collapsed models lies between 1.928 and 1.935\,km, while GeoKNN reaches 1.116\,km, although the level biases of the collapsed models differ by more than two orders of magnitude; this is the fixed-reference property discussed in Section~\ref{sec:spatial_evaluation}. Cross-city comparisons on the raw scale are more misleading still: a nearly uniform output in NYC receives 0.496\,km, whereas KG-Diff in BM, which retains about a quarter of the observed dispersion, receives 2.256\,km.

\begin{table}[ht]
\caption{Generation evaluations per city, sorted by $\mathrm{SAD}^{\star}$ within each city. Corr.\ is the correlation between modeled and observed regional means and is undefined for SeasonalMean, whose regional means are identical.}
\label{tab:percity}
\begin{center}
\footnotesize
\begin{tabular}{llrrrrrr}
\toprule
City & Model & SDR & Corr. & SAD (km) & $\mathrm{SAD}^{\star}$ & CLE & RMSE \\
\midrule
NYC & KG-Diff & 0.856 & 0.647 & 0.234 & 0.472 & 0.121 & 93.6 \\
 & GeoKNN & 0.202 & 0.231 & 0.400 & 0.807 & 0.123 & 111.3 \\
 & MCDiff & 0.041 & 0.412 & 0.478 & 0.964 & 0.131 & 679.7 \\
 & STK-Diff & 0.035 & 0.162 & 0.489 & 0.986 & 0.128 & 747.5 \\
 & MobiGPT & 2.7e-4 & $-0.027$ & 0.496 & 1.000 & 0.128 & 803.4 \\
 & 5GT-GAN & 1.0e-5 & 0.070 & 0.496 & 1.000 & 0.128 & 1532.0 \\
 & SeasonalMean & 4.0e-16 & -- & 0.496 & 1.000 & 0.128 & 87.9 \\
 & ZoomDiff & 0.357 & 0.003 & 0.527 & 1.061 & 0.131 & 430.9 \\
\midrule
DC & GeoKNN & 0.439 & 0.367 & 1.116 & 0.578 & 0.121 & 78.1 \\
 & MCDiff & 3.8e-3 & $-0.087$ & 1.928 & 0.998 & 0.124 & 943.2 \\
 & KG-Diff & 3.2e-3 & $-0.192$ & 1.929 & 0.999 & 0.123 & 8932.4 \\
 & 5GT-GAN & 1.0e-5 & $-0.077$ & 1.931 & 1.000 & 0.119 & 2295.2 \\
 & SeasonalMean & 6.3e-17 & -- & 1.931 & 1.000 & 0.119 & 52.6 \\
 & STK-Diff & 2.9e-3 & 0.068 & 1.933 & 1.001 & 0.120 & 2075.4 \\
 & MobiGPT & 5.6e-3 & $-0.135$ & 1.935 & 1.002 & 0.121 & 1018.5 \\
 & ZoomDiff & 0.089 & $-0.008$ & 1.969 & 1.020 & 0.125 & 364.4 \\
\midrule
BM & KG-Diff & 0.251 & 0.479 & 2.256 & 0.924 & 0.144 & 41.4 \\
 & ZoomDiff & 0.116 & $-0.036$ & 2.289 & 0.937 & 0.141 & 303.2 \\
 & MobiGPT & 0.025 & $-0.067$ & 2.424 & 0.992 & 0.138 & 833.4 \\
 & MCDiff & 5.7e-3 & $-0.083$ & 2.439 & 0.998 & 0.141 & 739.0 \\
 & SeasonalMean & 0.0 & -- & 2.443 & 1.000 & 0.138 & 26.8 \\
 & 5GT-GAN & 1.7e-4 & $-0.061$ & 2.443 & 1.000 & 0.138 & 774.1 \\
 & STK-Diff & 0.103 & $-0.064$ & 2.477 & 1.014 & 0.138 & 806.6 \\
 & GeoKNN & 0.415 & $-0.061$ & 4.735 & 1.939 & 0.137 & 29.0 \\
\bottomrule
\end{tabular}
\end{center}
\end{table}

\begin{figure}[!htbp]
  \centering
  \includegraphics[width=0.86\linewidth]{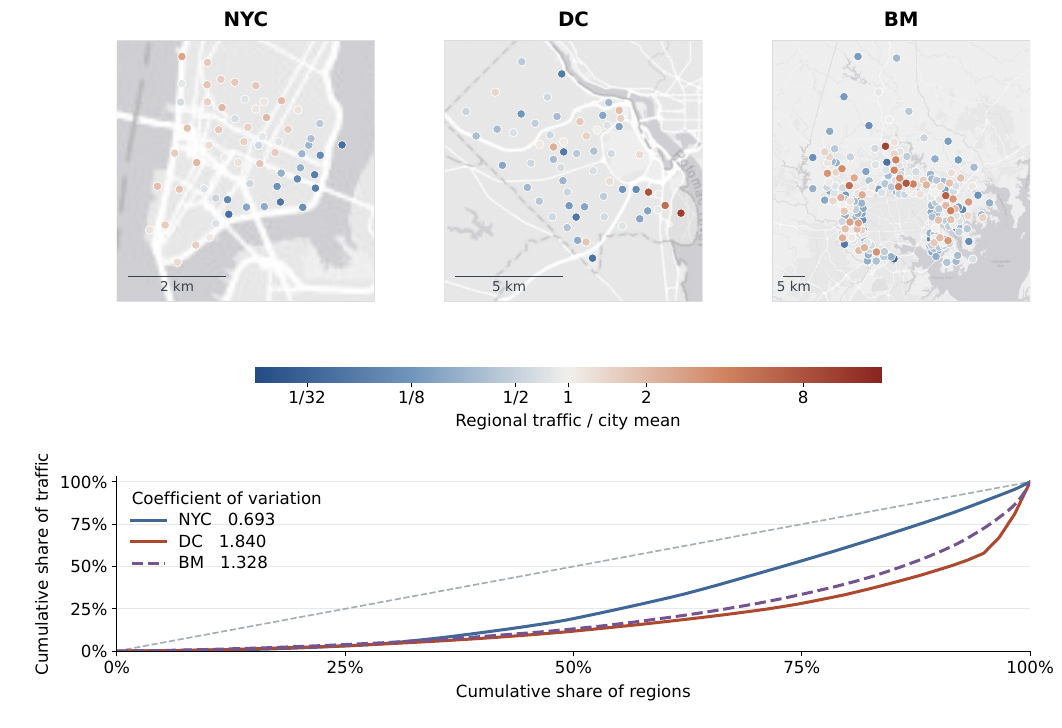}
  \caption{\textbf{Spatial concentration of observed mobile traffic.}
  Maps show mean hourly traffic at held-out regions divided by the mean across test regions in the same city, with a shared color scale.
  Curves show cumulative traffic shares after ranking regions by increasing mean traffic. The dashed diagonal represents equal traffic across regions.
  }
  \label{fig:observed-spatial-traffic}
\end{figure}

Figure~\ref{fig:observed-spatial-traffic} shows that the highest-traffic 20\% of test regions account for 38.5\%, 66.3\%, and 60.0\% of observed traffic in NYC, DC, and BM, respectively. This concentration makes it especially important to distinguish hotspots from the many lower-traffic regions in DC and BM. Assigning an elevated level to many lower-traffic regions can compress regional differences while raising the aggregate mean, increasing the level bias error (LBE).

\subsection{Effective Dimension of Metric Families} \label{apdx:effdim}

For each family of metrics, we compute the Spearman rank-correlation matrix across the evaluations of one track and summarize its redundancy by the effective dimension $(\sum_i \lambda_i)^2 / \sum_i \lambda_i^2$, where $\lambda_i$ are the eigenvalues of the matrix~\citep{edwards1972numerical}. This quantity equals $m$ for $m$ mutually uncorrelated metrics and one when all metrics rank the models identically. On the generation track, the eight conventional metrics carry an effective dimension of 2.10, with MAE and RMSE ranking the models identically, whereas the five PENTAD perspectives carry 3.71 and the five decision regrets 3.54 (Table~\ref{tab:effdim}). Forecasting estimates are based on four models.

\begin{table}[ht]
\caption{Effective dimension of each metric family. The conventional family contains MAE, RMSE, sMAPE, peak error, congestion miss cost, capacity-planning regret, hotspot migration distance, and volatility error. Efficiency is the effective dimension divided by the number of metrics $m$, and mean $|\rho|$ is the mean absolute pairwise rank correlation within the family.}
\label{tab:effdim}
\begin{center}
\small
\begin{tabular}{llrrrr}
\toprule
Track & Family & $m$ & Eff.\ dim. & Efficiency & Mean $|\rho|$ \\
\midrule
Generation & Conventional & 8 & 2.10 & 26\% & 0.54 \\
 & PENTAD & 5 & 3.71 & 74\% & 0.23 \\
 & Decision regret & 5 & 3.54 & 71\% & 0.26 \\
\midrule
Forecasting & Conventional & 8 & 1.30 & 16\% & 0.83 \\
 & PENTAD & 5 & 1.95 & 39\% & 0.59 \\
 & Decision regret & 5 & 1.86 & 37\% & 0.57 \\
\bottomrule
\end{tabular}
\end{center}
\end{table}

\subsection{Perturbation-Response Test for PENTAD} \label{apdx:perturb}

For each city, we apply five perturbations to the observed traffic field, each designed to alter one factor of the decomposition in Equation~\ref{eq:mean_field_decomposition} or the cross-window fluctuations. Volume scaling multiplies the field by a constant and is designed to change only the total volume $T$; temporal reshaping is designed to change the citywide temporal shares $p_t$; spatial reallocation is designed to change the regional shares $q_r$; interaction flattening is designed to move the region--time interaction $L[r,t]$ toward one while keeping both marginals; and dispersion collapse is designed to shrink the fluctuations of each cell across windows toward its mean.
We parameterize the mean field by its total mass, regional shares, temporal shares, and Sinkhorn canonical interaction. To reconstruct it, iterative proportional fitting rescales the canonical interaction to the specified regional and temporal shares, after which we multiply by the specified total mass. For mean-field interventions, the reconstructed mean is multiplied by the original cellwise window-to-mean ratios to preserve normalized fluctuations. Let $s \in (0,1]$ be the intervention strength. \textit{Level gain} multiplies total mass by $1+s$ and leaves both share vectors and the canonical interaction untouched. \textit{Temporal reshape} moves the time-of-week marginal a fraction $s$ towards a fixed Dirichlet target. \textit{Spatial reallocation} moves the regional marginal a fraction $s$ towards a random permutation of itself, redistributing regional shares while preserving total demand. \textit{Coupling flattening} interpolates the canonical interaction towards the uniform table and canonicalizes it again, then reconstructs the mean with the original marginals. \textit{Dispersion collapse} shrinks every window towards the mean week, leaving the mean field fixed and reducing only cross-window fluctuation. All randomness uses seed $20260901$.

The strength of each perturbation is chosen by bisection so that all five reach the same pointwise RMSE against the observed field, equal to $10\%$ of the observed field RMS. For the hit count, each metric is min--max normalized across the five perturbations within a city, and we check whether the intended metric has the largest normalized response. Specificity is measured separately as a metric's response to its intended perturbation divided by its largest response to any other perturbation, with the denominator floored at $10^{-12}$. Table~\ref{tab:perturb} reports the results. Responses to unintended perturbations are below $3\times10^{-9}$ in the respective metric units. These near-zero responses are consistent with numerical reconstruction effects. The large specificity ratios should therefore be interpreted as numerical separation within this controlled test.

\begin{table}[ht]
\caption{Response of PENTAD to RMSE-matched perturbations. Hits uses responses normalized per metric as described in the text. The response ratio compares the same metric across intended and unintended perturbations. The spatial ratio uses SAD in kilometres. All 15 city--perturbation combinations identify the intended perspective. RMSE mismatch is relative to the target RMSE.}
\label{tab:perturb}
\begin{center}
\small
\begin{tabular}{llrrr}
\toprule
Perturbation & Targeted perspective & Hits & Median response ratio & \shortstack{Max relative\\RMSE mismatch} \\
\midrule
Volume scaling & LBE & 3/3 & $1.0\times10^{11}$ & $7.0\times10^{-5}$ \\
Temporal reshaping & TPD & 3/3 & $2.6\times10^{9}$ & $6.6\times10^{-5}$ \\
Spatial reallocation & SAD & 3/3 & $1.7\times10^{11}$ & $9.3\times10^{-5}$ \\
Interaction flattening & CLE & 3/3 & $2.3\times10^{7}$ & $7.3\times10^{-5}$ \\
Dispersion collapse & DLD & 3/3 & $1.5\times10^{11}$ & $4.7\times10^{-5}$ \\
\midrule
Total & & 15/15 & $9.5\times10^{10}$ & $9.3\times10^{-5}$ \\
\bottomrule
\end{tabular}
\end{center}
\end{table}

\paragraph{Comparison with grouped errors and spatial checks.}
We extend the five RMSE-matched in Table~\ref{tab:perturb} with grouped errors and spatial checks, retaining the original perturbation strengths. All five interventions have a global RMSE of approximately 10\% of the observed field RMS. We form fixed, approximately equal-sized low-, middle-, and high-demand region groups from the unperturbed regional means and compute MAE and RMSE separately within each group. This follows the regional-stratification principle illustrated by STContext~\citep{chen2025stcontext}, using demand strata in our traffic data. Percentage errors use each city's observed field RMS. Table~\ref{tab:perturb_comparison} reports three-city medians, with each worst-group score selected within its city before aggregation.

For a fixed demand group $G_g$, where $W$, $H$, and $|G_g|$ are the numbers of windows, hourly positions, and regions in the group, and residuals $e_{wrt}=\widehat{x}_{wrt}-x_{wrt}$, the groupwise errors are
\begin{align}
 \operatorname{MAE}_g
 &=\frac{1}{WH|G_g|}\sum_{w=1}^{W}\sum_{r\in G_g}\sum_{t=1}^{H}|e_{wrt}|,\\
 \operatorname{RMSE}_g
 &=\left(\frac{1}{WH|G_g|}\sum_{w=1}^{W}\sum_{r\in G_g}\sum_{t=1}^{H}e_{wrt}^{2}\right)^{1/2}.
 \label{eq:grouped_spatial_errors}
\end{align}
Both errors are expressed as percentages by multiplying by $100/\operatorname{RMS}(X)$, with the same observed citywide RMS for every group and intervention. Worst-group errors are the maximum over $g$ within a city. We then report the median of each metric across cities.

For spatial checks, we report regional time-average RMSE following ZoomDiff~\citep{qi2025zoomdiff}, using both grand-mean and within-window aggregation. For residuals $e_{wrt}=\widehat{x}_{wrt}-x_{wrt}$, these are $\sqrt{\mathbb{E}_r[(\mathbb{E}_{w,t}e_{wrt})^2]}$ and $\sqrt{\mathbb{E}_{w,r}[(\mathbb{E}_t e_{wrt})^2]}$, respectively. We also evaluate the coefficient of determination $R^2$ on regional means, as in the type of spatial check reported by MCDiff~\citep{chai2026mcdiff}, and Pearson correlation $r$. We report $1-R^2$ and $1-r$ so that zero denotes agreement. Within a city, $1-R^2$ is proportional to squared grand-mean Spatial RMSE.

The grouped results identify which demand strata bear the errors. Across the three-city medians, spatial reallocation has low-demand-group MAE of $2.869\%$, compared with $0.855\%$ for volume scaling, while high-demand-group MAE is $7.131\%$ and $10.349\%$, respectively. Smaller regional-mean error can accompany weaker preservation of relative spatial structure. Spatial reallocation has lower Spatial RMSE ($7.553\%$ versus $8.111\%$), yet retains approximately $92.1\%$ of relative regional dispersion and has SAD$^{\star}=0.102591$. Volume scaling preserves relative regional dispersion and demand shares, with SDR equal to one and SAD$^{\star}$ equal to zero. Regional correlation also distinguishes these interventions. SDR adds an explicit retention ratio, and SAD$^{\star}$ measures geographic misallocation against uniform demand shares. Together with grouped errors, these diagnostics separate demand calibration from regional differentiation and allocation, giving researchers concrete properties to inspect when improving or selecting models.

The complete five-factor specificity results remain in Table~\ref{tab:perturb}. The spatial comparison adds group-specific error profiles and explicit dispersion and allocation diagnostics to that experiment.

\begin{table}[htbp]
\centering
\footnotesize
\renewcommand{\arraystretch}{1.16}
\setlength{\tabcolsep}{2.5pt}
\caption{Grouped errors and spatial checks under the five RMSE-matched perturbations from Table~\ref{tab:perturb}.}
\label{tab:perturb_comparison}
\begin{tabularx}{\linewidth}{@{}>{\raggedright\arraybackslash}X >{\columncolor{blue!7}}r r >{\columncolor{blue!7}}r r r >{\columncolor{blue!7}}r >{\columncolor{blue!7}}r@{}}
\toprule
Metric & \shortstack{Volume\\scaling} & \shortstack{Temporal\\reshaping} & \shortstack{Spatial\\reallocation} & \shortstack{Interaction\\flattening} & \shortstack{Dispersion\\collapse} & \shortstack{Median\\overlap $O$} & \shortstack{Median share (\%)\\volume : spatial} \\
\midrule
\multicolumn{8}{@{}l}{\textbf{Grouped errors}} \\
Low-demand-group MAE (\%) & 0.855 & 0.861 & 2.869 & 1.045 & 1.356 & 0.7077 & 23.0 : 77.0 \\
Low-demand-group RMSE (\%) & 1.370 & 1.992 & 7.819 & 2.342 & 2.213 & 0.5074 & 14.9 : 85.1 \\
Middle-demand-group MAE (\%) & 2.583 & 2.313 & 3.334 & 3.011 & 3.226 & 0.9439 & 48.7 : 51.3 \\
Middle-demand-group RMSE (\%) & 3.962 & 4.456 & 6.008 & 6.885 & 5.586 & 0.9586 & 39.8 : 60.2 \\
High-demand-group MAE (\%) & 10.349 & 8.986 & 7.131 & 7.693 & 8.718 & 0.9821 & 56.7 : 43.3 \\
High-demand-group RMSE (\%) & 16.807 & 16.619 & 14.251 & 15.868 & 16.246 & 0.9926 & 54.3 : 45.7 \\
Worst demand-group MAE (\%) & 10.349 & 8.986 & 7.508 & 7.693 & 8.718 & 0.9821 & 56.7 : 43.3 \\
Worst demand-group RMSE (\%) & 16.807 & 16.619 & 14.251 & 15.868 & 16.246 & 0.9932 & 54.1 : 45.9 \\
\addlinespace[5pt]
\multicolumn{8}{@{}l}{\textbf{Spatial checks}} \\
Spatial RMSE, regional means (\%) & 8.111 & $\approx 0$ & 7.553 & $\approx 0$ & $\approx 0$ & 0.9998 & 50.6 : 49.4 \\
Spatial RMSE, within windows (\%) & 8.199 & 0.474 & 7.676 & 0.437 & 2.557 & 0.9999 & 50.5 : 49.5 \\
Regional $1-R^2$ & 0.015672 & $\approx 0$ & 0.014920 & $\approx 0$ & $\approx 0$ & 0.9994 & 51.2 : 48.8 \\
Regional $1-r$ & $\approx 0$ & $\approx 0$ & 0.004714 & $\approx 0$ & $\approx 0$ & $\approx 0$ & 0.0 : 100.0 \\
\addlinespace[5pt]
\multicolumn{8}{@{}l}{\textbf{Our diagnostics}} \\
LBE & 0.100007 & $\approx 0$ & $\approx 0$ & $\approx 0$ & $\approx 0$ & $\approx 0$ & 100.0 : 0.0 \\
SDR & 1.000000 & 1.000000 & 0.921028 & 1.000000 & 1.000000 & $\approx 0$ & 0.0 : 100.0 \\
SAD$^{\star}$ & $\approx 0$ & $\approx 0$ & 0.102591 & $\approx 0$ & $\approx 0$ & $\approx 0$ & 0.0 : 100.0 \\
TPD & \cellcolor{white}$\approx 0$ & 0.002615 & \cellcolor{white}$\approx 0$ & $\approx 0$ & $\approx 0$ & \cellcolor{white}\textemdash & \cellcolor{white}\textemdash \\
CLE & \cellcolor{white}$\approx 0$ & $\approx 0$ & \cellcolor{white}$\approx 0$ & 0.045196 & $\approx 0$ & \cellcolor{white}\textemdash & \cellcolor{white}\textemdash \\
DLD & \cellcolor{white}$\approx 0$ & $\approx 0$ & \cellcolor{white}$\approx 0$ & $\approx 0$ & 0.145287 & \cellcolor{white}\textemdash & \cellcolor{white}\textemdash \\
\bottomrule
\end{tabularx}
\par\smallskip
\begin{minipage}{\textwidth}
\footnotesize
Values are medians across NYC, DC, and BM. Fixed, approximately equal-sized low-, middle-, and high-demand region groups are determined by unperturbed regional mean demand. Percentage errors use each city's observed field RMS. Worst-group values are selected within each city before taking the median. All five perturbations have global RMSE approximately equal to $10\%$ of observed RMS, controlling overall error magnitude. SDR equals one when relative regional dispersion is preserved. Other discrepancy scores have zero as their agreement value. $\approx 0$ denotes magnitude below $10^{-8}$.
\par\smallskip
Shading marks the spatial comparison, which uses volume scaling, spatial reallocation, and their two response summaries. For each city, let $a$ and $b$ be the absolute departures from the identity value under volume scaling and spatial reallocation. Percentage errors are converted to fractions. We report $O=4ab/(a+b)^2$ and $(V,S)=100(a,b)/(a+b)$. A dash indicates that both responses fall below $10^{-8}$ in all three cities. Each statistic is computed within each city and summarized independently by its median. The overlap of the median profile can therefore differ from the median overlap.
\end{minipage}
\end{table}

\subsection{Matched-Control Test of the Mean-Field Perspectives} \label{apdx:matched}

For each of the 12 forecasting outputs, we construct a matched control field whose total volume, temporal shares, spatial shares, and region--time interaction equal those of the output, so that the four mean-field perspectives agree with the original to within $2.6\times10^{-9}$ in CLE, and whose cross-window fluctuations are drawn from the observed field, so that the median DLD falls from 0.154 to zero. We then run the five decision tasks on the control field and on the original output and report the median relative gap in regret over the 12 evaluations (Table~\ref{tab:matched}). The gap is smallest for energy saving, whose decision rule depends mainly on the mean load of each region-hour, and largest for TSTR and congestion warning, which depend on how traffic fluctuates across windows. The construction changes dispersion and possibly cross-window dependence, so it does not isolate the effect of DLD alone, nor does it test whether all five perspectives together are sufficient.

\begin{table}[ht]
\caption{Median relative gap in decision regret between each forecasting output and its matched control field.}
\label{tab:matched}
\begin{center}
\small
\begin{tabular}{lrrrrr}
\toprule
Task & Capacity & Energy & Allocation & Warning & TSTR \\
\midrule
Median relative gap & 0.37 & 0.008 & 0.11 & 0.46 & 0.52 \\
\bottomrule
\end{tabular}
\end{center}
\end{table}

\subsection{Decision-Task Specifications} \label{apdx:tasks}

Beyond modeling quality, we evaluate whether model outputs support effective network decisions and downstream predictions. We consider five tasks, each with a specified decision rule, task loss, and observed-data reference. The protocol separates action selection on a decision block from cost measurement on a disjoint evaluation block. This allows us to assess the consequences of using model outputs rather than inferring practical value from prediction error alone.

\paragraph{Capacity Planning~(G1).}
This task evaluates whether modeled demand supports appropriate capacity allocation across regions. We provision each region at an upper quantile $\alpha$ of its modeled demand~\citep{koenker1978regression}. Given allocated capacity $c$ and observed demand $y$, the loss is
\begin{equation}
    \ell_{\mathrm{cap}}(c,y)
    =
    \lambda_{\mathrm{u}}(y-c)_{+}
    +
    \lambda_{\mathrm{o}}(c-y)_{+},
    \label{eq:capacity_loss}
\end{equation}
where $(z)_{+}=\max(z,0)$, and $\lambda_{\mathrm{u}}$ and $\lambda_{\mathrm{o}}$ specify the costs of insufficient and unused capacity, respectively. The observed-data reference applies the corresponding quantile rule to observed demand. This task distinguishes underprovisioning from overprovisioning, even when the two produce similar absolute prediction errors.

\paragraph{Energy Saving~(G2).}
This task evaluates whether model outputs identify low-demand periods in which cells can be put to sleep. A region-hour is assigned to sleep when its normalized modeled load falls below the threshold prescribed by the task's energy-versus-service loss. The cost balances energy savings against penalties for violating the service-level agreement~(SLA). The observed-data reference minimizes the same loss separately for each region-hour, rather than forcing a fixed proportion of cells to sleep. Keeping all cells active provides the inaction baseline.

\paragraph{Resource Allocation~(G3).}
This task evaluates whether limited resources are directed toward the regions with the greatest demand. At each hour, we select the $k$ regions with the highest modeled demand, where $k$ specifies the resource budget. The loss measures peak demand left uncovered by the selected regions. The reference selects the true top-$k$ regions using observed demand. This task therefore assesses whether the model identifies the locations that should receive priority, rather than whether it only reproduces citywide demand.

\paragraph{Congestion Warning~(G4).}
This task evaluates warning decisions for high-demand events~\citep{elmachtoub2022spo, mandi2024dfl}. An alarm is issued when modeled demand reaches the congestion threshold, estimated from observed decision data. The loss combines the fraction of missed exceedance severity and the false-alarm fraction. An observed-event oracle, always-alert policy, and never-alert policy provide explicit references. We report event recognition, cost, and incremental saving together. Paired forecasts support event-level prediction, while exchangeable generation outputs additionally define a permutation-invariant regional-hour alert schedule (Appendix~\ref{apdx:g4_extended}).

\paragraph{Synthetic-Data Utility~(G5).}
We assess whether model-produced traffic can support learning through a train-on-synthetic, test-on-real~(TSTR) task~\citep{esteban2017real}. A ridge forecaster is trained on synthetic traffic to predict next-day demand and evaluated on real traffic. A ridge forecaster trained on real data provides the reference. This reference is a comparison predictor, not a guaranteed optimum. The task evaluates whether the generated data preserve patterns that are useful for prediction on real observations.

\paragraph{Task-Specific Normalization.}
Let $C_j^{\mathrm{model}}$ and $C_j^{\mathrm{ref}}$ denote the evaluation costs of the model-based and reference procedures for task $j$. For capacity planning, resource allocation, and synthetic-data utility, we report
\begin{equation}
    \mathrm{Regret}_j
    =
    \frac{
        C_j^{\mathrm{model}}-C_j^{\mathrm{ref}}
    }{
        |C_j^{\mathrm{ref}}|
    },
    \qquad j \in \{1,3,5\},
    \label{eq:relative_decision_regret}
\end{equation}
when the reference cost is nonzero.

Energy-saving costs can change sign, and the warning reference has zero cost under the stated task. For these tasks, we instead normalize by the cost difference between the inaction baseline and the reference:
\begin{equation}
    \mathrm{Regret}_j
    =
    \frac{
        C_j^{\mathrm{model}}-C_j^{\mathrm{ref}}
    }{
        C_j^{\mathrm{base}}-C_j^{\mathrm{ref}}
    },
    \qquad j \in \{2,4\},
    \label{eq:range_normalized_regret}
\end{equation}
where $C_2^{\mathrm{base}}$ is the never-sleep cost and $C_4^{\mathrm{base}}$ is the never-alarm cost. With a positive denominator, a score of zero matches the reference, a score of one matches inaction, and a score above one indicates greater cost than inaction. Lower scores indicate better task performance. We report the five scores separately because they reflect different operational objectives.

Each task selects actions on a decision block and measures cost on a disjoint evaluation block of the test windows. The observed-data reference policies apply the same decision rule to observed traffic; for G5 the reference is a ridge forecaster trained on real data, which is a reference predictor rather than an optimum. Table~\ref{tab:tasks} lists the decision rules, losses, and operating points. Regret is normalized in two ways, as described in Section~\ref{sec:utility_evaluation}: for capacity planning, resource allocation, and synthetic-data utility, the cost difference from the reference is divided by the reference cost; for energy saving and congestion warning, whose reference cost is zero or can change sign, it is divided by the cost difference between inaction and the reference, so that zero matches the reference and one matches inaction.

The reference policies themselves were checked. An earlier energy-saving rule put a fixed 30\% of cells to sleep; because that rule does not minimize the task loss, a spatially scrambled field outperformed it with a regret of $-2.13$, which exposed the reference as suboptimal. The final rule therefore takes the cellwise minimizer of the same loss on which the models are scored, so the number of sleeping cells is an outcome rather than a parameter.
The held-out window indices are split into two disjoint halves by a deterministic permutation under seed $20260901$. Thresholds and fixed actions are selected on the decision block and costs are computed on the evaluation block. Weekly windows may overlap in underlying calendar hours, which is accounted for in the descriptive block-resampling analysis. For G4, the threshold is estimated once from observed decision data and applied to every model and reference. At the primary operating point the exact implemented loss is $C_{10}=10u+f$, where $u$ is missed exceedance severity divided by total evaluation severity and $f=\mathrm{FP}/N$ is the false-alarm count divided by the number of evaluation cells. The observed-event oracle costs zero and never alerting costs $10$, so regret is $R_{10}=u+f/10$. Always alerting has regret $(1-\pi)/10$, where $\pi$ is evaluation event prevalence. Appendix~\ref{apdx:g4_extended} supplies the complete formulation, all-model reference comparisons, and sensitivity grids.
We also compared the two-block protocol with a single-block variant in which actions are selected and costs are measured on the same windows: the median absolute difference in regret is 0.037 for capacity planning and 0.004 for resource allocation, and the two-block value is lower in 84\% and 74\% of the evaluations, respectively, so the single-block variant would report higher regret in most cases.

\subsection{Extended Result Analysis} \label{apdx:analysis}

\paragraph{The collapse is not an artifact of the evaluation.} Three checks support this. All metrics are computed by grouping each run's outputs by its own region index, without reshaping any array; the observed targets retain their full regional variation; and the same procedure yields SDR close to one on the forecasting track, with mean region-mean correlations between 0.900 and 0.999, so the measure is not saturated.
These findings describe the outputs saved after the training used in our experiments. We additionally evaluate the authors' released ZoomDiff implementation. Both this implementation and our revised benchmark implementation underestimate observed regional variation across the three cities and exhibit large LBEs, providing additional support for the observed low spatial dispersion retention.

\paragraph{Complementarity of the perspectives.} KG-Diff and GeoKNN, which retain regional dispersion, show that the perspectives complement each other: KG-Diff has the best $\sads$ and DLD among generation models but the worst LBE, whereas GeoKNN has the lowest TPD but an $\sads$ above one. SeasonalMean has the lowest LBE among generation models (Table~\ref{tab:main}).

\paragraph{Forecasting errors on the mean field are small overall, but the rankings by perspective differ from the ranking by paired error.} PatchTST has the lowest paired RMSE at 27.7, followed by DiffSTG at 38.4, LastDay at 44.1, and MobiFM at 50.8. Yet LastDay, which repeats the previous day, has the lowest value on four of the five PENTAD perspectives: TPD $9.3\times10^{-4}$, $\mathrm{SAD}^{\star}$ 0.036, CLE 0.024, and DLD 0.080; only LBE is led by PatchTST, at 0.01 against 0.04. While reducing pointwise error, the three learned models alter the region--time interaction and the distribution of cross-window fluctuations: their CLE lies between 0.091 and 0.237 and their DLD between 0.203 and 0.351, against 0.024 and 0.080 for LastDay. MobiFM is the worst on all five perspectives, with LBE 0.70 and $\mathrm{SAD}^{\star}$ 1.134, even though its SDR reaches 0.867: it preserves the amount of regional variation but misplaces both total volume and allocation. The lead of LastDay does not mean that a simple baseline is better. Its mean field is nearly the observed mean field shifted by one day, and the periodicity of traffic gives it a natural advantage on mean-field perspectives. The comparison shows instead that paired error and mean-field structure measure different things: a forecaster with low RMSE can still depart from the observations in its average structure.

\paragraph{Decision results by task on the generation track.}
KG-Diff, with the highest three-city mean LBE of $123.38$,
incurs a capacity cost more than 140 times that of the reference policy and a TSTR regret of 146.40, whereas GeoKNN has a TSTR regret of 0.54. Resource-allocation regret lies between 0.439 and 0.631 for all generation models; KG-Diff and GeoKNN, which retain regional variation, are the lowest but still far from the reference. The extended G4 comparison identifies the mechanism behind the $0.090$ warning regrets of 5GT-GAN and STK-Diff. Both raise alerts everywhere and exactly match the always-alert policy in every city. Their balanced accuracy is $0.500$ and incremental cost saving is zero. The additional mean-profile policy yields the same conclusion without depending on generated-window order. ZoomDiff alerts on $24.9\%$, $38.0\%$, and $50.2\%$ of cells in NYC, DC, and BM, with regrets $0.768$, $0.683$, and $0.560$, all above always alerting. Its mean-profile regret is $0.115$. SeasonalMean, at $0.965$, remains close to never alerting. Recognition metrics and explicit constant-policy references therefore distinguish selective warning capability from frequent alerts (Tables~\ref{tab:g4_recognition}--\ref{tab:g4_generation_profile}).

\paragraph{Decision results on the forecasting track.} PatchTST has regrets between 0.007 and 0.15 across the five tasks, and DiffSTG between 0.015 and 0.24. LastDay is almost indistinguishable from the reference policy on capacity planning, energy saving, and resource allocation, at 0.00, $-0.002$, and about zero, while PatchTST has lower warning regret, $0.119$ against $0.173$, and lower TSTR regret, $0.15$ against $0.28$. The expanded G4 evaluation also compares both models with always alerting. PatchTST achieves $F_1=0.759$ and balanced accuracy $0.855$, and saves $34.2\%$ and $55.7\%$ of always-alert cost in BM and DC at the primary point. NYC lies beyond its primary-point cost crossover. The sensitivity analysis shows where these event-recognition gains translate into additional decision value (Appendix~\ref{apdx:g4_extended}). On this track, CLE reaches a rank correlation of $+1.00$ with both energy-saving and resource-allocation regret, against $+0.47$ for paired RMSE, although these correlations rest on only four models.

\subsection{Figure and Table Details} \label{apdx:figdetails}

\paragraph{Figure~\ref{fig:spatial}.} (a) $\mathrm{SAD}^{\star}$ versus SDR for the 24 generation evaluations; cities have distinct colors and markers. The dashed line marks uniform allocation ($\mathrm{SAD}^{\star}=1$). Paired labels count 15 runs below SDR $0.05$ (shaded) and 9 at or above it. (b) Spearman correlation with SDR, ordered by absolute magnitude, with $\mathrm{SAD}^{\star}$ highlighted. (c) Three-city mean SDR (filled markers) and individual city values (open markers), grouped by track; the dashed line marks observed dispersion. In (a) and (c), dotted lines mark SDR $=0.05$. SDR axes are linear below $10^{-5}$ and logarithmic above it.

\paragraph{Table~\ref{tab:main}.} Results are three-city means per model. SDR measures preserved regional dispersion, where 1 matches the observations; $\mathrm{SAD}^{\star}$ is spatial allocation error relative to the uniform-allocation reference, where 1 equals uniform allocation. PENTAD scores and decision regrets are lower-is-better; energy and warning regrets use range normalization, where 1 matches inaction. RMSE is computed against the mean profile for generation and on paired horizons for forecasting, so the two tracks are not comparable in this column. Very small values are written in e-notation. Src: AR author-released code, PF paper-based reproduction, BN benchmark-native baseline. All experiments are run based on three random seeds, and the average results are reported, which guarantees the reproducibility of our findings.

\paragraph{Figure~\ref{fig:pentad}.} (a) Three-city mean PENTAD scores for eight generation and four forecasting models. Each column is divided by its maximum within its track; longer, darker bars indicate larger relative error, and pale tracks indicate the full 0--1 range. Colors are comparable only within a perspective and track, not across them. The spatial column uses SAD$^{\star}$, as in Table~\ref{tab:main}. (b) City-averaged responses to five RMSE-matched perturbations, using raw SAD (km). Numbers show targeted responses; unlabelled off-target responses are at most $2.1\times10^{-9}$, versus a minimum targeted response of $3.0\times10^{-3}$. Colors use a separate logarithmic scale with a floor of $10^{-9}$.

\paragraph{Figure~\ref{fig:decisions}.} (a) Energy-saving regret for all 24 generation evaluations, sorted in ascending order; each point is one model--city evaluation. The dashed line marks inaction (regret 1): 5 evaluations improve on it, 14 are equal within $10^{-4}$, and 5 perform worse. (b) Within-city Spearman correlations between RMSE or a PENTAD score and each of the five decision regrets on the generation track, averaged over the three cities; the color scale is shown at right. Dashed hollow cells mark correlations whose sign differs across cities; their means are still reported. SAD and SAD$^{\star}$ have identical within-city ranks.

\begin{table}[ht]
\caption{The five decision tasks and their operating points. Regret is normalized by the reference cost for G1, G3, and G5 (Equation~\ref{eq:relative_decision_regret}) and by the cost range between inaction and the reference for G2 and G4 (Equation~\ref{eq:range_normalized_regret}).}
\label{tab:tasks}
\begin{center}
\small
\begin{tabular}{p{2.4cm}p{3.0cm}p{4.9cm}p{1.9cm}}
\toprule
Task & Decision rule & Loss and reference & Normalization \\
\midrule
G1 Capacity planning & provision each region at the 0.95 quantile of modeled demand & $\lambda_{\mathrm{u}}(y-c)_{+}+\lambda_{\mathrm{o}}(c-y)_{+}$ with $\lambda_{\mathrm{u}}/\lambda_{\mathrm{o}}=19$; the same quantile rule on observed demand & reference \\
G2 Energy saving & sleep a region-hour when normalized load is below $1/4$ & energy saved minus SLA penalty, penalty weight 4; cellwise minimizer on observed demand & range \\
G3 Resource allocation & select the top $\lceil 0.10R\rceil$ regions per hour & uncovered peak demand; observed top-$k$ regions & reference \\
G4 Congestion warning & alarm at the observed 0.90 quantile & $C_{10}=10u+\mathrm{FP}/N$, with $u$ the missed-severity fraction; observed-event oracle, always alert, never alert & range \\
G5 Synthetic-data utility & ridge next-day forecaster trained on model output & forecast error on real data; ridge forecaster trained on real data & reference \\
\bottomrule
\end{tabular}
\end{center}
\end{table}

\clearpage
\subsection{Data curation and reusable evaluation resources}
\label{apdx:curation}
The upstream resources supply hourly regional traffic, geographic and socioeconomic context, regional partitions, knowledge-graph information, and available model implementations. Benchmark curation establishes a common evaluation unit across these inputs. Regional IDs and hourly records are aligned with their context. Generation uses 168-hour windows at a daily stride, and forecasting pairs the first 84 hours with the following 84 hours. Source test regions are retained, while validation regions are derived within the source training partition. Normalization is fitted on training data, and the saved outputs retain region and window indices for evaluation in physical units.

\begin{figure}[htbp]
\centering
\includegraphics[width=\textwidth]{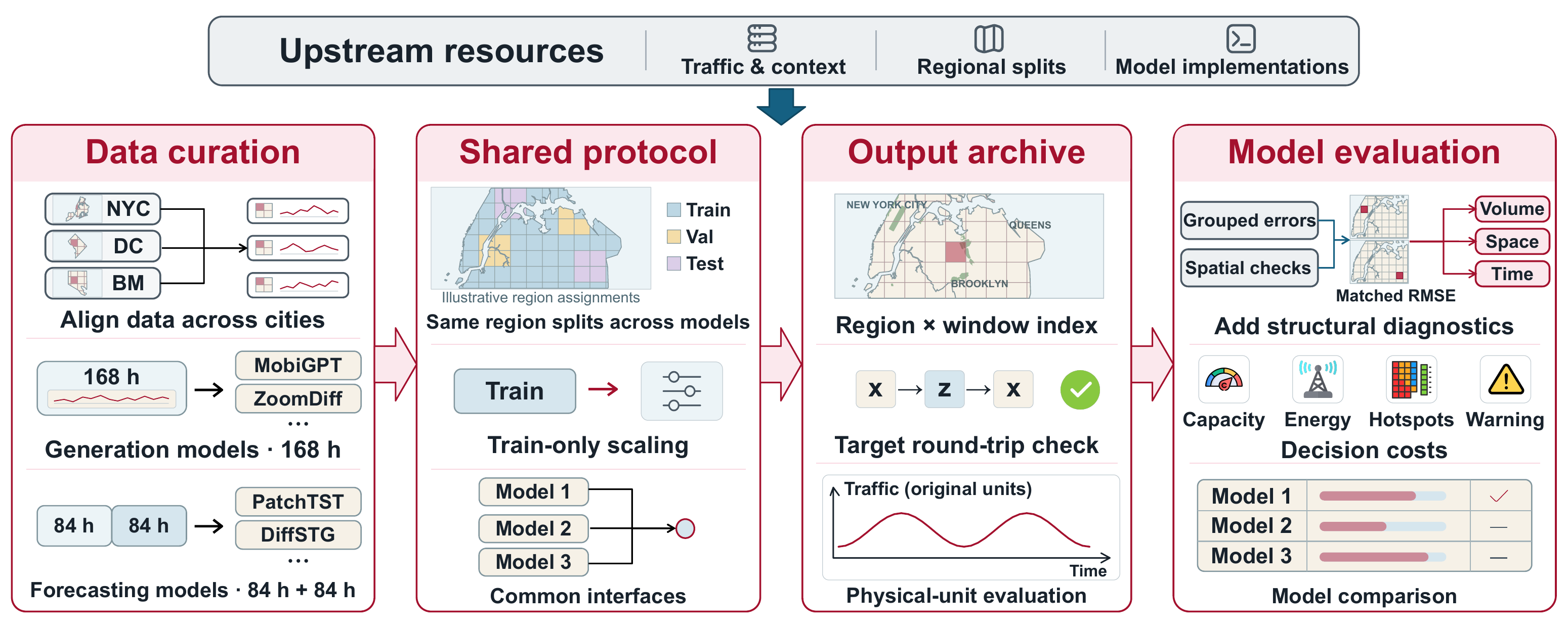}
\caption{Benchmark construction and use. Gray represents previous work, while red highlights our new contributions.}
\label{fig:curation_pipeline}
\end{figure}

The resulting resource combines aligned targets, common model interfaces, indexed output archives, and evaluation code. Researchers can compute grouped errors, spatial diagnostics, and operational costs on the same indexed outputs, with generation and forecasting kept as distinct tracks. This supports reproducible comparisons of modeling choices under common partitions, targets, and decision rules. Figure~\ref{fig:curation_pipeline} distinguishes inherited resources from benchmark additions. Appendix~\ref{apdx:models} documents the adaptations, and Appendices~\ref{apdx:g4_extended} and~\ref{apdx:operating_sensitivity} illustrate policy comparisons over operating ranges.

\clearpage
\subsection{Congestion warning with explicit constant-policy references}
\label{apdx:g4_extended}

\paragraph{Thresholds, events, and alarms.}
Let $\mathcal D$ and $\mathcal E$ be the disjoint decision and evaluation window sets obtained with the published split seed $20260901$. For a quantile $q$, the citywide threshold is
\begin{equation}
 \tau_q=Q_q\!\left(\{X_{wrt}:w\in\mathcal D,\ r=1,\ldots,R,\ t=1,\ldots,H\}\right).
 \label{eq:g4_threshold_global}
\end{equation}
The spatial sensitivity analysis also uses regional thresholds
\begin{equation}
 \tau_{q,r}=Q_q\!\left(\{X_{wrt}:w\in\mathcal D,\ t=1,\ldots,H\}\right).
 \label{eq:g4_threshold_regional}
\end{equation}
Both definitions use observed decision data only. With the appropriate threshold $\tau_i$ for an evaluation cell $i=(w,r,t)$, define the event, severity, and model alarm by
\begin{equation}
 E_i=\mathbf 1\{X_i\geq\tau_i\},\qquad
 s_i=(X_i-\tau_i)_+,\qquad A_i=\mathbf 1\{\widehat X_i\geq\tau_i\}.
 \label{eq:g4_event}
\end{equation}
The weak inequality matches the existing implementation. Threshold ties are counted as events with zero severity. Every model and constant policy uses exactly the same observed threshold and evaluation cells.

\paragraph{Exact loss and the published normalization.}
Let $N=|\mathcal E|RH$, $S=\sum_i s_i$, and $\lambda=c_{\mathrm{miss}}/c_{\mathrm{FA}}$. Set $c_{\mathrm{FA}}=1$ without loss of generality. For $S>0$, the implemented loss is
\begin{align}
 u(A)&=\frac{\sum_i s_i(1-A_i)}{S}, &
 f(A)&=\frac{1}{N}\sum_i A_i(1-E_i),\\
 C_\lambda(A)&=\lambda u(A)+f(A).
 \label{eq:g4_exact_cost}
\end{align}
Thus missed severity is normalized by total evaluation severity, whereas false alarms are normalized by the total number of evaluation cells. The miss coefficient is not an unnormalized charge per physical unit of demand. The observed-event oracle $A_i^*=E_i$ has zero loss, and the never-alert policy has loss $\lambda$. The existing regret therefore equals
\begin{equation}
 R_\lambda(A)=\frac{C_\lambda(A)}{\lambda}
 =u(A)+\frac{f(A)}{\lambda}
 =1-\operatorname{Recall}_{s}(A)+\frac{\mathrm{FP}}{\lambda N}.
 \label{eq:g4_decomposition}
\end{equation}
Here $\operatorname{Recall}_{s}=\sum_i s_iA_i/S$ is severity-weighted recall. If $S=0$, missed-severity loss is zero but the original range-normalized regret is undefined. Such evaluation cases are retained with an undefined regret.

Missing congestion can delay intervention and allow service degradation to persist, whereas false alarms may trigger unnecessary checks or actions. We therefore use $\lambda=10$ as the benchmark reference setting, weighting normalized missed-congestion severity ten times as heavily as the normalized false-alarm term. Under this setting, always alerting is a strong baseline: it avoids all missed-congestion penalties and incurs only false-alarm costs. To outperform it, a model must reduce false alarms enough to offset the cost of any congestion it misses.

\paragraph{Always-alert and decision-selected constant policies.}
Write $\pi=N^{-1}\sum_iE_i$ for evaluation prevalence. The always-alert policy has
\begin{equation}
 C_\lambda(A^{\mathrm{always}})=1-\pi,\qquad
 R_\lambda(A^{\mathrm{always}})=\frac{1-\pi}{\lambda}.
 \label{eq:g4_always}
\end{equation}
Consequently, $q=0.90$ and $\lambda=10$ naturally give an always-alert regret close to $0.09$. This value establishes cost relative to never alerting, but an incremental comparison requires the always-alert reference as well. We report
\begin{align}
 \Delta_{\mathrm{always}}(A)
 &=R_\lambda(A^{\mathrm{always}})-R_\lambda(A)
 =\frac{\mathrm{TN}}{\lambda N}-u(A),\\
 \operatorname{Skill}_{\mathrm{always}}(A)
 &=1-\frac{C_\lambda(A)}{C_\lambda(A^{\mathrm{always}})}.
 \label{eq:g4_incremental_skill}
\end{align}
The skill ratio is defined when the always-alert cost is positive. If that cost is zero, we retain the raw cost difference and report the ratio as undefined. Positive values indicate additional decision value over always alerting. For $u(A)>0$, this value is positive exactly when
\begin{equation}
 \lambda<\lambda_A^*\equiv\frac{\mathrm{TN}}{Nu(A)}.
 \label{eq:g4_crossover}
\end{equation}
The crossover exposes the exchange between avoiding false alarms and missing severe events. A policy with $u=0$ and positive true negatives beats always alerting at every positive cost ratio. An always-alert-equivalent policy ties it at every cost ratio.

We additionally select between always-alert and never-alert using their losses on $\mathcal D$, then evaluate that selected constant on $\mathcal E$. When decision severity is positive, always alerting is selected if $1-\pi_{\mathcal D}<\lambda$. Ties select never alerting. The resulting policy is a feasible reference chosen without evaluation outcomes. An ex post minimum of the two evaluation costs is also retained as a separately labeled hindsight reference in the accompanying data.

\paragraph{Recognition metrics.}
We report alert rate $(\mathrm{TP}+\mathrm{FP})/N$, precision $\mathrm{TP}/(\mathrm{TP}+\mathrm{FP})$, recall $\mathrm{TP}/(\mathrm{TP}+\mathrm{FN})$, $F_1=2\mathrm{TP}/(2\mathrm{TP}+\mathrm{FP}+\mathrm{FN})$, and false-positive rate $\mathrm{FP}/(\mathrm{FP}+\mathrm{TN})$. Balanced accuracy and Matthews correlation are
\begin{align}
 \mathrm{BA}&=\tfrac12\left(\frac{\mathrm{TP}}{\mathrm{TP}+\mathrm{FN}}+
                               \frac{\mathrm{TN}}{\mathrm{TN}+\mathrm{FP}}\right),\\
 \mathrm{MCC}&=\frac{\mathrm{TP}\,\mathrm{TN}-\mathrm{FP}\,\mathrm{FN}}
 {\sqrt{(\mathrm{TP}+\mathrm{FP})(\mathrm{TP}+\mathrm{FN})(\mathrm{TN}+\mathrm{FP})(\mathrm{TN}+\mathrm{FN})}}.
\end{align}
Zero denominators are reported as undefined. An always-alert policy has recall one, false-positive rate one, precision equal to prevalence, and balanced accuracy one half whenever both classes occur. Its MCC is undefined. Threshold-free AUROC and average precision are also provided at the primary operating point, using modeled demand as the score. These recognition measures and the severity-weighted cost answer different questions and are reported together.

\paragraph{Generation and forecasting are evaluated separately.}
Forecast outputs have paired future targets, so the cellwise recognition measures have their usual predictive interpretation. The generator comparison uses indexed windows as an offline diagnostic. To evaluate exchangeable generated windows through a stable decision rule, we add a permutation-invariant generation policy
\begin{equation}
 \overline{\widehat X}^{\mathcal D}_{rt}
 =\frac{1}{|\mathcal D|}\sum_{w\in\mathcal D}\widehat X_{wrt},\qquad
 A^{\mathrm{profile}}_{wrt}=\mathbf1\{\overline{\widehat X}^{\mathcal D}_{rt}\geq\tau_r\},
 \label{eq:g4_generation_profile}
\end{equation}
where $\tau_r=\tau_q$ for a citywide threshold. This policy uses only model decision samples, applies the resulting regional-hour schedule to evaluation windows, and is unchanged by permutations within the generated decision block. It is reported separately, alongside the indexed results. Twenty generated-window permutations at the primary point are retained as an additional alignment diagnostic.

\paragraph{Sensitivity grid and spatial strata.}
The full grid uses
\begin{equation}
 q\in\{0.80,0.85,0.90,0.95,0.975\},\qquad
 \lambda\in\{0.1,0.25,0.5,1,2,5,10,20,50\},
\end{equation}
under both citywide and regional thresholds. Ratios below one are included because they permit never alerting to be the preferred constant. Across three cities this gives $135$ conditions per threshold definition and policy. Low, middle, and high demand strata are deterministic equal-count groups based on observed decision-block regional means, with ties broken by region ID. Thresholds remain fixed within each city and definition while scores are computed separately in each stratum. Severity normalization is recomputed within a stratum. Stratum and city scores use separate normalizations and are computed independently. The data retain all $30{,}240$ model, constant-policy, and stratum records across the predefined grid.

\paragraph{Results and their scope.}
The original warning regrets were reproduced within $1.11\times10^{-16}$ before updating ZoomDiff. At the reference operating point, STK-Diff and the GAN raise alerts everywhere in all three cities and exactly match the always-alert policy. The explicit reference therefore identifies their zero incremental warning value at this point. ZoomDiff has mean indexed regret $0.670$ and mean-profile regret $0.115$, both above the always-alert reference of $0.090$. In the paired forecasting track, PatchTST achieves three-city mean $F_1=0.759$, balanced accuracy $0.855$, AUROC $0.976$, and average precision $0.841$. The always-alert reference has $F_1=0.176$ and balanced accuracy $0.500$. PatchTST saves $34.2\%$ and $55.7\%$ of always-alert cost in BM and DC, respectively, at $q=0.90$, $\lambda=10$. NYC lies beyond its cost crossover, and the three-city mean regret is $0.119$, compared with $0.090$ for always alerting.

With citywide thresholds, PatchTST improves on the decision-selected constant in $101/135$ predefined conditions and improves on LastDay in $128/135$. With regional thresholds, the corresponding counts are $55/135$ and $56/135$, which makes the spatial definition of congestion material to model selection. For citywide $q=0.90$, PatchTST's always-alert crossovers are $3.485$ in NYC, $23.212$ in DC, and $15.336$ in BM. At $\lambda=1$ it reduces always-alert cost in all three cities, with a mean reduction of $85.1\%$. ZoomDiff mean-profile schedules improve on the decision-selected constant in $18/135$ citywide and $0/135$ regional settings. The complete grid connects model choice to the cost ratio and spatial definition of congestion.

Under regional thresholds, PatchTST outperforms the decision-selected constant policy in all tested cities and quantiles at $\lambda\in\{0.25,0.5,1\}$, but does not outperform it at any tested $\lambda\geq2$. Thus, the same model outputs can provide additional decision value under one operating setting and lose that advantage under another.

\paragraph{Descriptive uncertainty.}
An independent check uses $3{,}000$ circular calendar-block bootstrap resamples, preserving the evaluation mask and all regions and relative hours within each selected block. With seven-day blocks, PatchTST's BM and DC cost-saving intervals are $[26.1\%,41.8\%]$ and $[45.0\%,63.8\%]$, respectively. With fourteen-day blocks they are $[24.3\%,42.8\%]$ and $[44.3\%,64.4\%]$. For NYC, estimated cost savings relative to always alerting remain negative under both block lengths. These intervals quantify calendar-sampling uncertainty conditional on the archived trained outputs and decision-block threshold.

\begin{table}[!ht]
\caption{G4 recognition quality at the published operating point. Values are equal-weight city means at citywide $q=0.90$ and $\lambda=10$.}
\label{tab:g4_recognition}
\centering\small\setlength{\tabcolsep}{3.5pt}
\begin{tabular}{@{}lrrrrrrr@{}}
\toprule
Model & Alert rate & Precision & Recall & $F_1$ & FPR & BA & MCC \\
\midrule
\multicolumn{8}{@{}l}{\textit{Generation, indexed windows}} \\
KG-Diff & 0.544 & 0.161 & 0.725 & 0.253 & 0.524 & 0.600 & 0.133 \\
MCDiff & 0.816 & 0.101 & 0.823 & 0.180 & 0.815 & 0.504 & 0.006 \\
MobiGPT & 0.990 & 0.100 & 0.989 & 0.182 & 0.990 & 0.500 & -- \\
STK-Diff & 1.000 & 0.100 & 1.000 & 0.182 & 1.000 & 0.500 & -- \\
ZoomDiff & 0.377 & 0.099 & 0.373 & 0.155 & 0.377 & 0.498 & -0.003 \\
5GT-GAN & 1.000 & 0.100 & 1.000 & 0.182 & 1.000 & 0.500 & -- \\
SeasonalMean & 0.020 & -- & 0.036 & 0.046 & 0.018 & 0.509 & -- \\
GeoKNN & 0.190 & 0.178 & 0.383 & 0.226 & 0.168 & 0.607 & 0.150 \\
Always alert & 1.000 & 0.100 & 1.000 & 0.182 & 1.000 & 0.500 & -- \\
Never alert & 0.000 & -- & 0.000 & 0.000 & 0.000 & 0.500 & -- \\
\midrule
\multicolumn{8}{@{}l}{\textit{Forecasting, paired horizons}} \\
MobiFM & 0.170 & 0.503 & 0.560 & 0.451 & 0.128 & 0.716 & 0.422 \\
DiffSTG & 0.078 & 0.717 & 0.574 & 0.637 & 0.025 & 0.775 & 0.608 \\
PatchTST & 0.089 & 0.794 & 0.729 & 0.759 & 0.020 & 0.855 & 0.736 \\
LastDay & 0.109 & 0.619 & 0.685 & 0.649 & 0.046 & 0.819 & 0.611 \\
Always alert & 1.000 & 0.097 & 1.000 & 0.176 & 1.000 & 0.500 & -- \\
Never alert & 0.000 & -- & 0.000 & 0.000 & 0.000 & 0.500 & -- \\
\bottomrule
\end{tabular}
\par\smallskip
\begin{minipage}{\textwidth}\footnotesize
A dash denotes a metric not defined in all three cities. Per-city values and denominator counts are retained in the accompanying data. Generation with archived indexing is an offline diagnostic, while forecasting uses paired future targets. The decision-block mean-profile generation policy is reported separately.
\end{minipage}
\end{table}

\begin{table}[!ht]
\caption{G4 cost and incremental value over always alerting at citywide $q=0.90$ and $\lambda=10$.}
\label{tab:g4_incremental}
\centering\small\setlength{\tabcolsep}{3.5pt}
\begin{tabular}{@{}lrrrr@{}}
\toprule
Model & Severity recall & Regret & \shortstack{Always-alert\\regret} & \shortstack{Saving vs\\always (\%)} \\
\midrule
\multicolumn{5}{@{}l}{\textit{Generation, indexed windows}} \\
KG-Diff & 0.747 & 0.300 & 0.090 & -233.468 \\
MCDiff & 0.821 & 0.253 & 0.090 & -180.564 \\
MobiGPT & 0.990 & 0.099 & 0.090 & -10.509 \\
STK-Diff & 1.000 & 0.090 & 0.090 & 0.000 \\
ZoomDiff & 0.364 & 0.670 & 0.090 & -644.715 \\
5GT-GAN & 1.000 & 0.090 & 0.090 & 0.000 \\
SeasonalMean & 0.037 & 0.965 & 0.090 & -972.058 \\
GeoKNN & 0.418 & 0.597 & 0.090 & -563.537 \\
Always alert & 1.000 & 0.090 & 0.090 & 0.000 \\
Never alert & 0.000 & 1.000 & 0.090 & -1011.180 \\
\midrule
\multicolumn{5}{@{}l}{\textit{Forecasting, paired horizons}} \\
MobiFM & 0.723 & 0.288 & 0.090 & -218.592 \\
DiffSTG & 0.763 & 0.240 & 0.090 & -164.629 \\
PatchTST & 0.883 & 0.119 & 0.090 & -31.040 \\
LastDay & 0.831 & 0.173 & 0.090 & -90.840 \\
Always alert & 1.000 & 0.090 & 0.090 & 0.000 \\
Never alert & 0.000 & 1.000 & 0.090 & -1006.979 \\
\bottomrule
\end{tabular}
\par\smallskip
\begin{minipage}{\textwidth}\footnotesize
Each entry is the equal-weight mean of the three city values. Savings are first computed relative to each city's own always-alert cost. Positive savings indicate incremental value. The same formula yields zero for an always-alert-equivalent model at every cost ratio.
\end{minipage}
\end{table}

\begin{table}[!ht]
\caption{Permutation-invariant generation warning schedules. Profile alarms are chosen from generated decision-block means and evaluated on observed evaluation windows.}
\label{tab:g4_generation_profile}
\centering\small\setlength{\tabcolsep}{3.5pt}
\begin{tabular}{@{}lrrrrrr@{}}\toprule
Model & \shortstack{Indexed\\regret} & \shortstack{Profile\\regret} & \shortstack{Always\\regret} & Profile $F_1$ & Profile BA & \shortstack{Profile\\saving (\%)} \\
\midrule
KG-Diff & 0.300 & 0.245 & 0.090 & 0.253 & 0.595 & -171.591 \\
MCDiff & 0.253 & 0.090 & 0.090 & 0.182 & 0.500 & 0.000 \\
MobiGPT & 0.099 & 0.090 & 0.090 & 0.182 & 0.500 & 0.000 \\
STK-Diff & 0.090 & 0.090 & 0.090 & 0.182 & 0.500 & 0.000 \\
ZoomDiff & 0.670 & 0.115 & 0.090 & 0.182 & 0.501 & -27.678 \\
5GT-GAN & 0.090 & 0.090 & 0.090 & 0.182 & 0.500 & 0.000 \\
SeasonalMean & 0.965 & 0.965 & 0.090 & 0.046 & 0.509 & -972.058 \\
GeoKNN & 0.597 & 0.597 & 0.090 & 0.226 & 0.607 & -563.537 \\
Always alert & 0.090 & 0.090 & 0.090 & 0.182 & 0.500 & 0.000 \\
Never alert & 1.000 & 1.000 & 0.090 & 0.000 & 0.500 & -1011.180 \\
\bottomrule\end{tabular}
\par\smallskip
\begin{minipage}{\textwidth}\footnotesize
Values are three-city means at citywide $q=0.90$ and $\lambda=10$. The indexed column uses the current generation outputs. Profile metrics evaluate a regional-hour schedule applied to observed evaluation windows. Savings are relative to each city's always-alert cost before averaging.
\end{minipage}
\end{table}

\begin{table}[!ht]
\caption{PatchTST warning recognition and incremental value in each city at citywide $q=0.90$ and $\lambda=10$.}
\label{tab:g4_city_incremental}
\centering\small
\begin{tabular}{@{}lrrrrr@{}}
\toprule
City & $F_1$ & BA & Model regret & Always-alert regret & Saving (\%) \\
\midrule
NYC & 0.690 & 0.809 & 0.257 & 0.091 & -183.0 \\
DC & 0.788 & 0.878 & 0.040 & 0.090 & 55.7 \\
BM & 0.800 & 0.877 & 0.059 & 0.090 & 34.2 \\
\bottomrule
\end{tabular}
\par\smallskip
\begin{minipage}{\textwidth}\footnotesize
BA denotes balanced accuracy. Positive savings indicate lower cost than always alerting. The city-specific crossovers in Table~\ref{tab:g4_crossovers} characterize where this advantage holds.
\end{minipage}
\end{table}

\begin{table}[!ht]
\caption{The miss-to-false-alarm cost ratio below which each forecaster improves on always alerting at citywide $q=0.90$.}
\label{tab:g4_crossovers}
\centering\small\setlength{\tabcolsep}{3.5pt}
\begin{tabular}{@{}lrrr@{}}\toprule
Model & NYC & DC & BM \\
\midrule
MobiFM & 2.057 & 10.252 & 2.559 \\
DiffSTG & 2.007 & 7.932 & 5.397 \\
PatchTST & 3.485 & 23.212 & 15.336 \\
LastDay & 2.380 & 14.644 & 9.394 \\
\bottomrule\end{tabular}
\end{table}

\begin{table}[!ht]
\caption{Full-grid counts of lower G4 cost than simple policies. Each threshold definition contains three cities, five event quantiles, and nine cost ratios.}
\label{tab:g4_full_grid}
\centering\small\setlength{\tabcolsep}{3.5pt}
\begin{tabular}{@{}lrrrr@{}}\toprule
& \multicolumn{2}{c}{Citywide thresholds} & \multicolumn{2}{c}{Regional thresholds} \\
\cmidrule(lr){2-3}\cmidrule(lr){4-5}
Model & vs always & \shortstack{vs selected\\constant} & vs always & \shortstack{vs selected\\constant} \\
\midrule
\multicolumn{5}{@{}l}{\textit{Generation mean-profile policy}} \\
KG-Diff & 49/135 & 30/135 & 27/135 & 0/135 \\
MCDiff & 0/135 & 0/135 & 4/135 & 0/135 \\
MobiGPT & 0/135 & 0/135 & 0/135 & 0/135 \\
STK-Diff & 0/135 & 0/135 & 0/135 & 0/135 \\
ZoomDiff & 36/135 & 18/135 & 20/135 & 0/135 \\
5GT-GAN & 0/135 & 0/135 & 0/135 & 0/135 \\
SeasonalMean & 49/135 & 7/135 & 45/135 & 0/135 \\
GeoKNN & 56/135 & 19/135 & 45/135 & 0/135 \\
\midrule
\multicolumn{5}{@{}l}{\textit{Paired forecasting}} \\
MobiFM & 79/135 & 71/135 & 48/135 & 7/135 \\
DiffSTG & 80/135 & 80/135 & 50/135 & 30/135 \\
PatchTST & 101/135 & 101/135 & 60/135 & 55/135 \\
LastDay & 91/135 & 88/135 & 60/135 & 42/135 \\
\bottomrule\end{tabular}
\par\smallskip
\begin{minipage}{\textwidth}\footnotesize
Only strict improvements are counted. Ties remain in the denominator. The constant policy is selected using decision data only. Counts report strict improvements across the predefined evaluation grid.
\end{minipage}
\end{table}

\subsection{Additional sensitivity in capacity, energy, and hotspot decisions}
\label{apdx:operating_sensitivity}
The additional analysis evaluates all 36 main model-city outputs, including the updated ZoomDiff, using the original decision and evaluation split. G1 varies the capacity quantile $\alpha\in\{0.50,0.75,0.90,0.95,0.99\}$ and coherently changes the under-provisioning to over-provisioning cost ratio to $\alpha/(1-\alpha)$. G2 varies the SLA penalty over $\{1,2,4,8,16\}$. G3 varies the hotspot budget fraction over $\{0.02,0.05,0.10,0.20,0.30\}$. This yields 540 model-city-operating-point evaluations. All grid entries are retained in the accompanying CSV files. Before updating ZoomDiff, the 108 original G1--G3 values were reproduced with maximum absolute discrepancy $7.11\times10^{-15}$.

\begin{table}[!ht]
\caption{Decision-ranking sensitivity across all three cities and five operating points per task.}
\label{tab:additional_ranking_sensitivity}
\centering\small
\begin{tabular}{@{}llrr@{}}
\toprule
Task & Parameter & LastDay wins & Comparisons \\
\midrule
G1 capacity & $\alpha$ & 14 & 15 \\
G2 energy & SLA penalty & 15 & 15 \\
G3 hotspot & Budget fraction & 14 & 15 \\
\bottomrule
\end{tabular}
\par\smallskip
\begin{minipage}{\textwidth}\footnotesize
A win means strictly lower normalized regret than PatchTST on the same city and operating point. Counts report strict improvements on the specified grid.
\end{minipage}
\end{table}

\begin{table}[!ht]
\caption{Sensitivity of the generation-track energy result to the SLA penalty.}
\label{tab:energy_sla_sensitivity}
\centering\small
\begin{tabular}{@{}rrrr@{}}
\toprule
SLA penalty & Near inaction or worse & Better than inaction & Total \\
\midrule
1 & 7 & 17 & 24 \\
2 & 15 & 9 & 24 \\
4 & 19 & 5 & 24 \\
8 & 22 & 2 & 24 \\
16 & 24 & 0 & 24 \\
\bottomrule
\end{tabular}
\par\smallskip
\begin{minipage}{\textwidth}\footnotesize
Near inaction or worse denotes normalized regret of at least $0.999$. The complementary column uses regret below $0.999$. Each penalty includes all eight generators in all three cities. The original penalty is four.
\end{minipage}
\end{table}

\begin{figure*}[t]
\centering
\includegraphics[width=\textwidth]{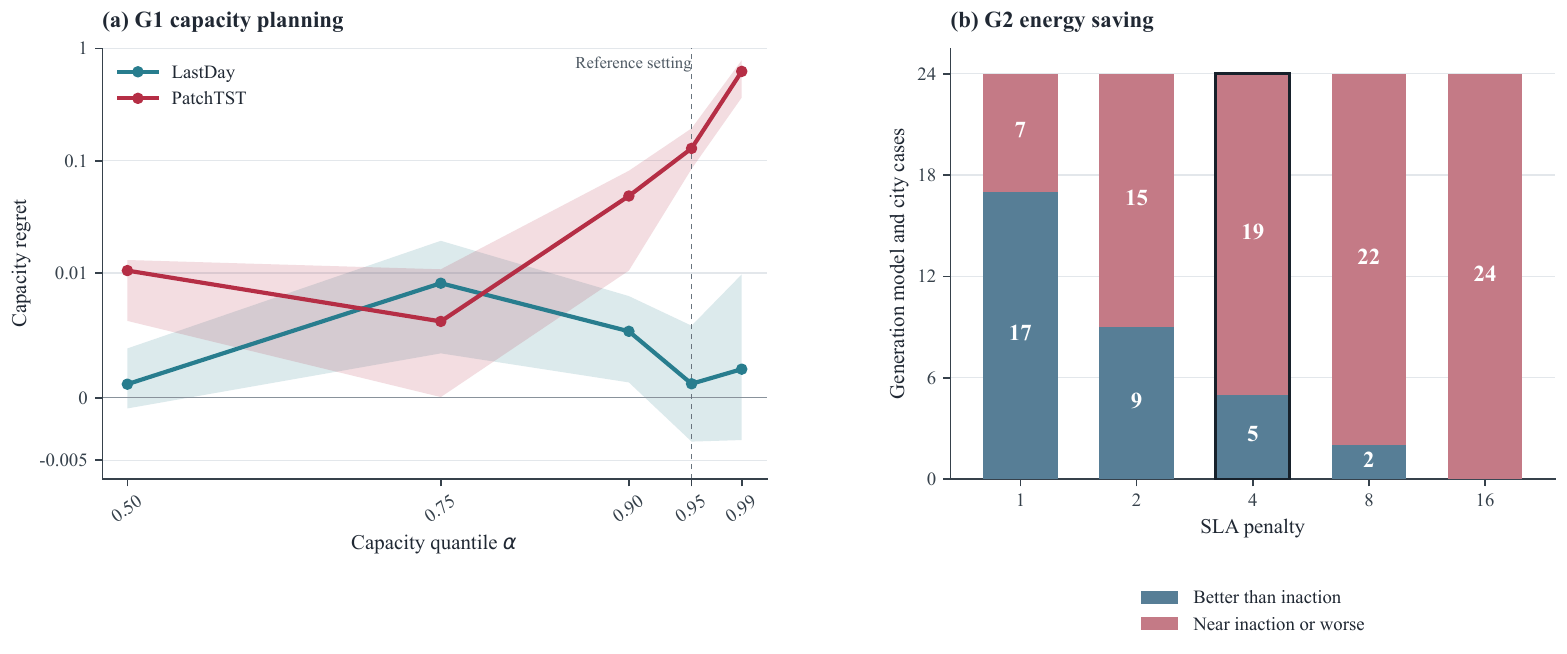}
\caption{Operating ranges in capacity planning and energy saving. In (a), lines show three-city means and bands show city minima and maxima. The vertical scale is linear within $\pm0.01$ and logarithmic outside. In (b), each bar includes all 24 generation cases, with regret at least $0.999$ classified as near inaction or worse. The dashed line and outlined bar mark the reference settings.}
\label{fig:g1_g2_operating_points}
\end{figure*}

The capacity and energy sweeps are visualized in Figure~\ref{fig:g1_g2_operating_points}. LastDay's advantage over PatchTST persists in 14 of 15 capacity comparisons, all 15 energy comparisons, and 14 of 15 hotspot comparisons, even though PatchTST has stronger pointwise prediction accuracy in the main evaluation. G2 also exposes a meaningful operating boundary. The number of generation cases at or near inaction rises from seven at a penalty of one to all 24 at a penalty of sixteen. These results extend the evidence for task-specific model selection while making the role of operational costs explicit.

\begin{figure*}[t]
\centering
\includegraphics[width=\textwidth]{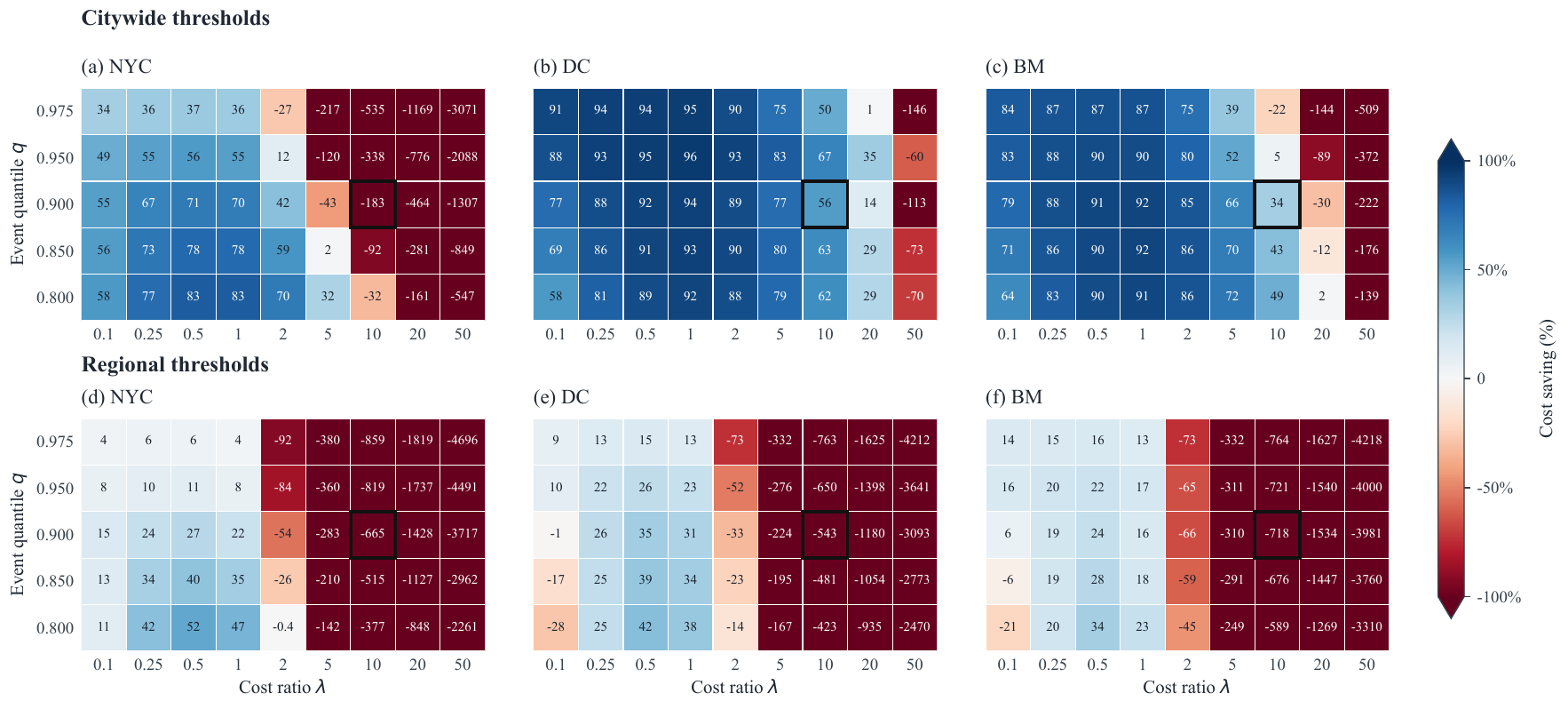}
\caption{G4 operating ranges for PatchTST. Cells show percentage cost savings over the constant policy selected on decision data across all 270 city, threshold, and cost combinations. Positive values favor PatchTST. Black outlines mark $q=0.90$ and $\lambda=10$. Color saturates outside $[-100\%,100\%]$, while annotations retain the actual values.}
\label{fig:g4_full_operating_grid}
\end{figure*}

\clearpage

\end{document}